\documentclass[times, review, 10pt]{elsarticle}
\usepackage{times}
\usepackage{setspace}
\usepackage{caption}
\usepackage{graphicx}
\usepackage{amsmath}
\usepackage{amsthm}
\usepackage{makecell}
\usepackage{booktabs}
\usepackage{algorithm}
\usepackage[table]{xcolor} 

\newif\ifshowrevisions
\showrevisionsfalse 
\newcommand{\rev}[1]{%
  \ifshowrevisions\textcolor{blue}{#1}\else#1\fi
}

\newcommand{\markrevisionbibitem}[1]{%
  \expandafter\def\csname univadRevBib@#1\endcsname{}%
}
\markrevisionbibitem{jiang2024trex2}
\markrevisionbibitem{xing2025unsupervised}
\markrevisionbibitem{zhang2025dc}
\markrevisionbibitem{fan2026finegrainedad}
\markrevisionbibitem{guo2025memory}
\markrevisionbibitem{zhang2025odmgis}
\markrevisionbibitem{liu2026advancing}
\markrevisionbibitem{liu2026entropy}
\markrevisionbibitem{shu2026adversarial}
\markrevisionbibitem{li2026prototype}
\markrevisionbibitem{chen2026mpfr}
\markrevisionbibitem{yang2026explainable}

\NewDocumentCommand{\univadRevisionBibitem}{o m}{%
  \par\normalcolor
  \ifshowrevisions
    \ifcsname univadRevBib@#2\endcsname\color{blue}\fi
  \fi
  \IfNoValueTF{#1}{\univadOriginalBibitem{#2}}{\univadOriginalBibitem[#1]{#2}}%
}
\AddToHook{env/thebibliography/begin}{%
  \let\univadOriginalBibitem\bibitem
  \let\bibitem\univadRevisionBibitem
}

\definecolor{cvprpink}{rgb}{0.91,0.33,0.5}
\definecolor{cvprblue}{rgb}{0.21,0.49,0.74}
\usepackage{algorithmic}
\usepackage{amsmath}
\usepackage{hyperref}
\usepackage{amssymb}
\usepackage{booktabs}
\usepackage{multirow}
\usepackage[capitalize]{cleveref}
\crefname{section}{Sec.}{Secs.}
\Crefname{section}{Section}{Sections}
\Crefname{table}{Table}{Tables}
\crefname{table}{Tab.}{Tabs.}
\usepackage{bbding}
\usepackage{overpic}
\usepackage{subfigure}
\usepackage{xcolor}   
\usepackage{xcolor}         
\usepackage{amsmath}
\usepackage{multirow}
\usepackage{graphicx}
\usepackage{colortbl}
\usepackage{caption}
\usepackage{times}
\usepackage{soul}
\usepackage{url}
\usepackage{graphicx}
\usepackage{amsmath}
\usepackage{amsthm}
\usepackage{booktabs}
\usepackage{algorithm}
\usepackage{algorithmic}
\usepackage{enumitem}
\usepackage{color}
\usepackage{colortbl}
\usepackage{xcolor}
\usepackage{todonotes}
\usepackage{amsmath}
\usepackage{amssymb}
\usepackage{diagbox} 
\usepackage{sidecap}

\DeclareRobustCommand\onedot{\futurelet\@let@token\@onedot}

\makeatother

\journal{Pattern Recognition}

\usepackage{todonotes}
\begin{document}
\begin{frontmatter}
\title{UniVAD: A Unified Framework for Detecting Unseen Anomalies with Visual Test-Time Prompts}

\author[1]{Guangpin Tao}
\ead{tgpin@smail.nju.edu.cn}
\author[1]{Tianjia Jiang}
\ead{522024330029@smail.nju.edu.cn}
\author[2]{Wei Zhu}
\ead{zhuweisgs2@js.chinamobile.com}
\author[3]{Minglei Yuan}
\ead{mlyuan@aufe.edu.cn}
\author[4]{Shirong Zou}
\ead{zousr@guangzhou.csg.cn}
\author[4]{Yixuan Wang}
\ead{wangyixuan@guangzhou.csg.cn}
\author[1]{Tong Lu\corref{cor1}}
\ead{lutong@nju.edu.cn}
\cortext[cor1]{Corresponding author}
\affiliation[1]{organization={State Key Laboratory for Novel Software Technology, Nanjing University}, city={Nanjing}, country={China}}
\affiliation[2]{organization={China Mobile Zijin Innovation Institute}, city={Nanjing}, country={China}}
\affiliation[3]{organization={Anhui University of Finance and Economics}, city={Hefei}, country={China}}
\affiliation[4]{organization={Guangzhou Power Supply Bureau, Guangdong Power Grid Co., Ltd.}, city={Guangdong}, country={China}}

\begin{abstract}
\rev{General anomaly detection (GAD) aims to detect unseen anomalies with a single model and no further training on the target task. Existing methods make limited use of test-time visual prompts. We propose UniVAD, which supports normal-only, anomalous-only, and contrastive visual prompts.} UniVAD consists of two core components: dynamic prototype mapping (DPM) and compact prototype constraint (CPC). DPM constructs dynamic prototypes from prompt embeddings for both local patch and global image tokens, facilitating anomaly classification. CPC enforces separation between normal and anomalous tokens within the same anomaly category, improving the discriminability of latent visual representations. Episodic training uses image labels and pixel masks to supervise prototype-based classification at both levels and improve generalization to unseen tasks.  Extensive experiments on \textit{twelve} real-world datasets under various prompt settings show \rev{higher mean anomaly detection and localization scores for UniVAD on the main benchmarks}. 
\end{abstract}
\begin{keyword}
Anomaly detection, General anomaly detection, Visual in-context learning.
\end{keyword}
\end{frontmatter}
\doublespacing
\begin{figure*}[t]
  \centering
   \includegraphics[width=1\linewidth]{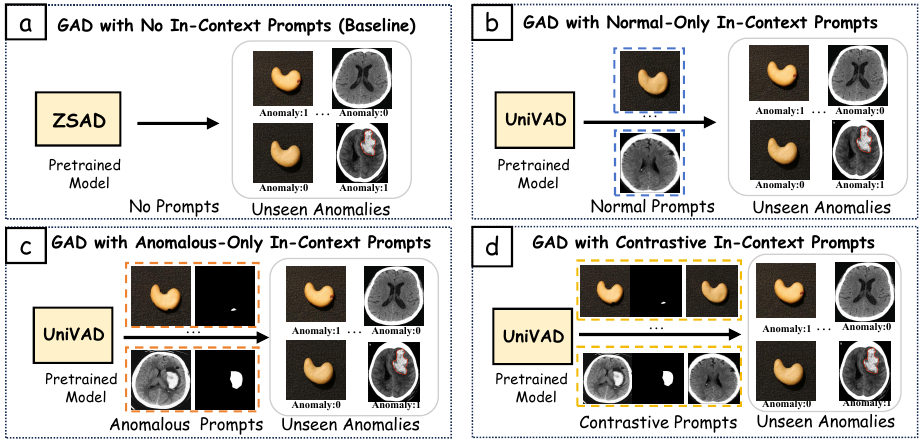}
   \caption{(a): ZSAD method~\cite{zhouanomalyclip} relies on no visual prompts. \rev{UniVAD supports (b) normal-only, (c) anomalous-only, and (d) contrastive prompting. In (c) and (d), each anomalous prompt image is paired with its pixel-level anomaly mask.}
   }
   \label{fig:flex}
\end{figure*}

\begin{figure*}[ht]
  \centering
   \includegraphics[width=0.9\linewidth]{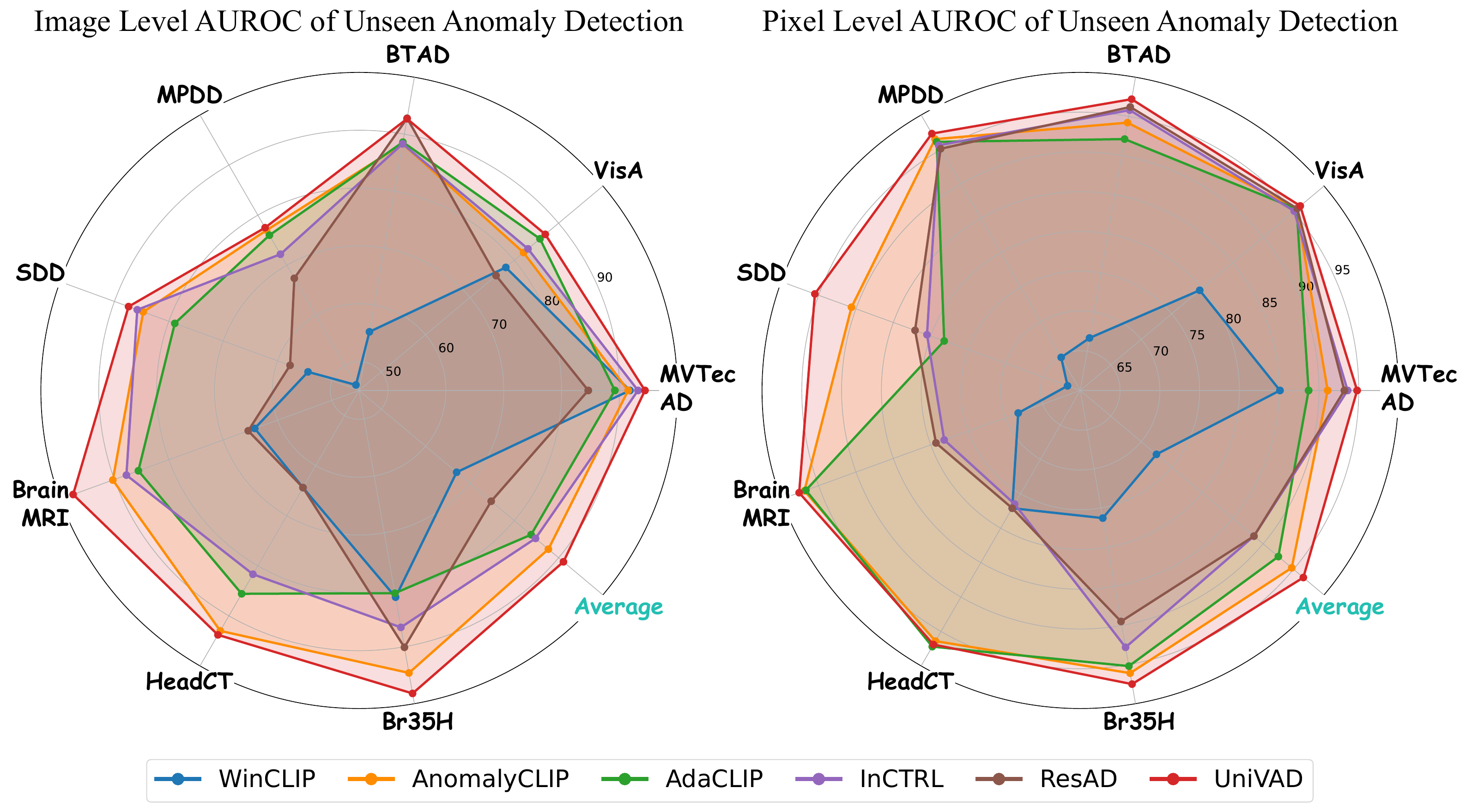}
   \caption{
 We evaluate unseen anomaly detection across \textbf{eight} real-world datasets spanning both industrial and medical domains, and report the average performance over all datasets. UniVAD with contrastive visual prompts not only achieves substantial performance gains over existing methods but also demonstrates a strong generalization capability across diverse application scenarios. For pixel-level AUROC, InCTRL denotes the localization extension listed as InCTRL$^{\dagger}$ in Table~\ref{tab:normal_ap}.
   }
   \label{fig:metrics}
\end{figure*}
\section{Introduction}\label{section:Introduction}
Anomaly detection (AD), aiming at detecting samples that substantially deviate from the majority (\textit{i.e.} normal) distribution, is widely used in industrial quality inspection, medical lesion analysis, and intelligent decision-making systems~\cite{zhang2025odmgis,yang2026explainable,zhang2023multi}. Deep learning-based AD methods~\cite{roth2022towards,liu2026entropy,xing2025unsupervised,yang2024slsg,liu2026advancing} have recently achieved significant progress in one-for-one~/~many settings, where a separate model is trained for a specific task (\textit{i.e.}, hazelnut) containing several sub-tasks (\textit{i.e.}, crack, cut, and hole). However, these one-to-one/many methods require additional training to detect unseen anomalies in new tasks due to a lack of generalization ability~\cite{zhouanomalyclip,zhu2024toward}. Furthermore, growing concerns over data privacy and the need for rapid proof-of-concept have driven increasing demand for anomaly detection on new tasks without additional training. In response, general anomaly detection (GAD), which utilizes a single, pre-trained model to detect unseen anomalies across diverse tasks without requiring further training or fine-tuning, has garnered significant research attention. However, existing GAD methods struggle to effectively leverage task-specific anomaly information, resulting in suboptimal performance and limited flexibility. In particular, they \rev{make limited use of task-specific visual examples as test-time prompts}. For example,  zero-shot anomaly detection (ZSAD)~\cite{jeong2023winclip,zhouanomalyclip,cao2024adaclip} methods learn task-agnostic anomaly prototypes with large \rev{vision-language models} (VLMs). However, they ignore the examples available in real scenarios that contain key task-specific anomaly information for improved performance. Existing prompt-based GAD methods~\cite{zhu2024toward,yao2024resad} perform the one-class classification (OCC~\cite{edocc}) based on the residual presentation with normal prompts. However, they do not support flexible task prompts for inference, including using anomalous-only examples (\textit{e.g.}, some medical anomaly localization tasks) or contrastive prompts for better performance.
\begin{figure*}[ht]
  \centering
   \includegraphics[width=1\linewidth]{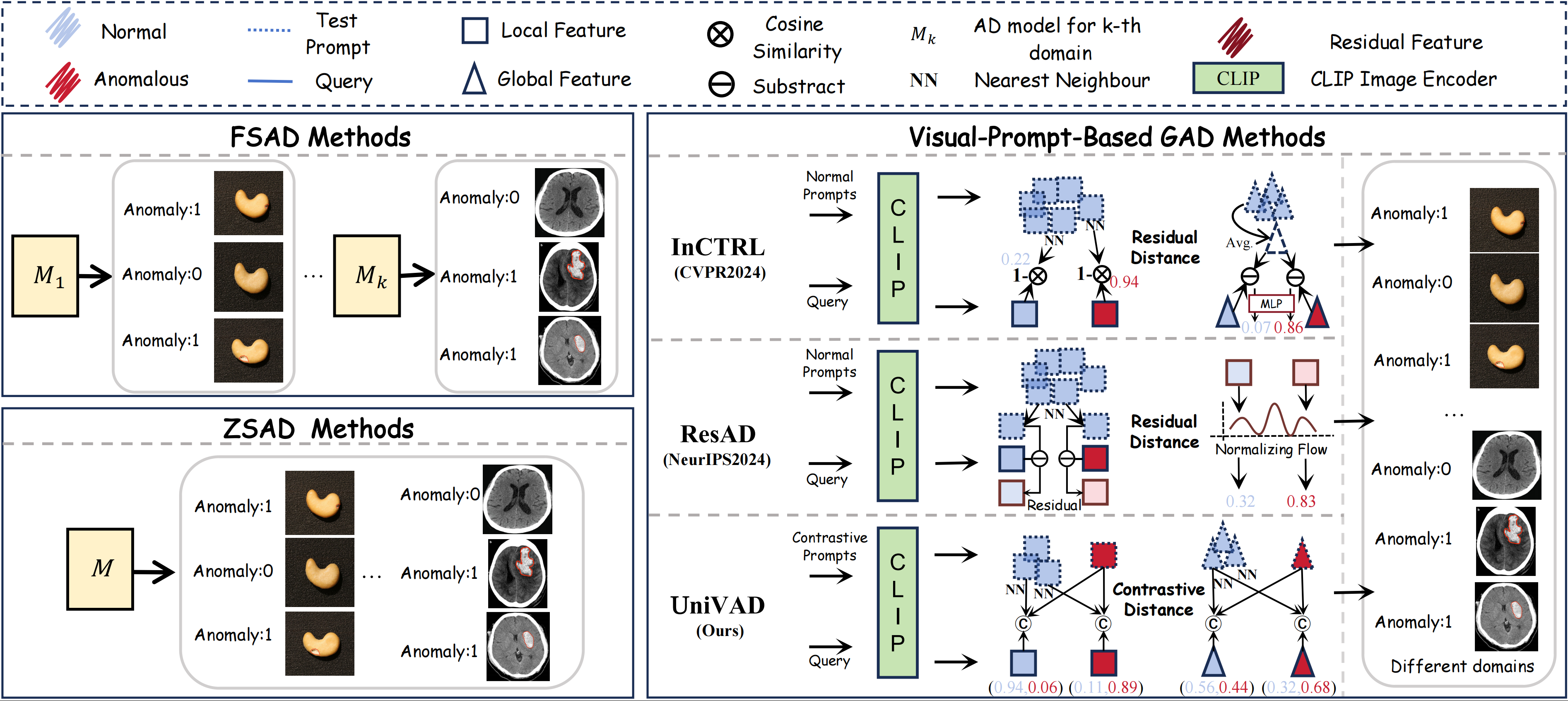}
   \caption{
   Comparison of the proposed UniVAD with existing methods. Few-shot anomaly detection (FSAD) methods~\cite{ding2022catching,zhang2025dc,li2024promptad} train domain-specific models with a few normal/anomalous samples but fail to detect unseen anomalies. Zero-shot anomaly detection (ZSAD) methods~\cite{jeong2023winclip,zhouanomalyclip,cao2024adaclip}  detect unseen anomalies based on the similarity with the learned general prototype in the text space; however, neglecting domain-specific anomaly information limits their generalist detection performance. Existing visual-prompt-based methods~\cite{zhu2024toward,yao2024resad} exploit limited normal prompts through residual modeling and mainly formulate anomaly detection as one-class classification, \rev{limiting their use of visual prompts across scenarios.} In contrast, UniVAD dynamically constructs task-specific prototypes from \rev{normal-only, anomalous-only, or contrastive prompts} and performs prompt-conditioned binary discrimination without target-task training or fine-tuning.}
   \label{fig:setting}
\vspace{-2mm} 
\end{figure*}

To this end, we propose UniVAD for unseen anomaly detection and localization with \rev{test-time visual prompts} (Figs.~\ref{fig:flex} and~\ref{fig:metrics}). UniVAD formulates anomaly detection as prompt-conditioned binary discrimination (Fig.~\ref{fig:setting}). \rev{Each anomalous prompt image requires a pixel-level mask.}
UniVAD adapts CLIP image and patch tokens with lightweight adapters trained through episodic, prototype-based classification. Each training episode pairs prompts with separate queries from one auxiliary task. The Compact Prototype Constraint draws same-class tokens together and separates normal from anomalous tokens. At inference, Dynamic Prototype Mapping builds task-specific prototypes from \rev{the supplied visual prompts} with fixed weights. With contrastive prompts, adapted prompt image tokens serve as image-level prototypes. At the patch level, it selects the closest normal token for each query and pools features inside the mask to represent the appearance of the annotated anomaly.
\rev{Our contributions are as follows.}
\begin{itemize}
\setlength{\itemsep}{-2pt}
\item \rev{We present UniVAD for detecting and localizing anomalies in unseen tasks. Depending on the examples available at inference, the framework uses normal-only, anomalous-only, or contrastive visual prompts with fixed model weights.}
\item We introduce Dynamic Prototype Mapping (DPM) and Compact Prototype Constraint (CPC). \rev{DPM addresses variation in normal appearance with query-specific prototypes. CPC reduces overlap between normal and anomalous embeddings, making prototypes derived from few visual prompts more reliable.}
\item We evaluate UniVAD on 12 industrial and medical datasets \rev{across the supported prompt configurations and quantify sensitivity to prompt selection}. With contrastive prompts, UniVAD improves mean image- and pixel-level AUROC over AnomalyCLIP by 3.4 and 1.9 percentage points, respectively.
\end{itemize}

 


\section{Related Work}
\label{sec:related_work}
\subsection{One-for-One/Many In-domain AD.} Existing unsupervised anomaly detection methods, such as reconstruction-based methods~\cite{li2026prototype, chen2026mpfr, zavrtanik2021reconstruction, liu2026advancing}\rev{,} synthesis-based methods~\cite{li2021cutpaste, zavrtanik2021draem}, \rev{and} embedding-based methods~\cite{guo2025memory,deng2022anomaly,tien2023revisiting,roth2022towards,yang2024slsg}, \rev{assume that only normal data are available for training because anomalous samples are scarce. They perform well on datasets such as} MVTec~AD~\cite{bergmann2019mvtec} and VisA~\cite{zou2022spot} \rev{under an in-domain protocol.}  However, in practical applications, these methods suffer from (1) the requirement for a specific anomaly detection model for every task, due to a lack of generalization ability to detect unseen anomalies, and  (2) the inability to detect anomalies according to available prompts dynamically during inference, which is not friendly to flexible applications in real-world scenarios.

\subsection{Few-Shot Anomaly Detection (FSAD).} 
FSAD methods use a small set of target-domain examples. \rev{PatchCore}~\cite{roth2022towards} \rev{scores query patches by their nearest-neighbor distances to a memory bank of normal patch features. Sheynin et~al.}~\cite{sheynin2021hierarchical} \rev{train a hierarchical generator on normal patches at multiple scales and use discriminators to identify image transformations.} DRA~\cite{ding2022catching} learns disentangled anomaly representations from a few anomalous examples. \mbox{PromptAD}~\cite{li2024promptad} appends anomaly suffixes to normal prompts in CLIP's text space and uses an explicit anomaly margin for one-class prompt learning. \rev{\mbox{FineGrainedAD}}~\cite{fan2026finegrainedad} \rev{learns text prompts at the image, foreground, and component levels and aligns them with the corresponding visual features to localize anomalies.} Methods that learn detectors or text prompts repeat this fitting step on examples from each new target domain.
\subsection{General Anomaly Detection (GAD).} 
\paragraph{Zero-Shot Anomaly Detection (ZSAD)} \rev{Vision-language models} (VLMs)~\cite{radford2021learning} show excellent generalization capabilities demonstrated on popular downstream vision tasks ~\cite{xie2022clims}. WinCLIP~\cite{jeong2023winclip} first introduces VLMs (CLIP) to zero-shot anomaly detection by designing a large number of hand-crafted text prompts. AnomalyCLIP~\cite{zhouanomalyclip} learns textual embeddings to obtain category-agnostic anomaly prototypes and detect anomalies by calculating visual embedding similarity with them. Similarly, AdaCLIP~\cite{cao2024adaclip} incorporates both static and dynamic learnable prompts to improve performance.  However, due to the lack of domain-specific anomaly knowledge,  the performance of these methods is insufficient to meet the needs of practical applications.

\paragraph{Prompt-Based General Anomaly Detection} 
RegAD~\cite{huang2022registration} leverages learnable registration to align tokens of the query image and normal prompts and identifies category-agnostic anomalies based on the distance between query tokens with the normal distribution. InCTRL~\cite{zhu2024toward} and ResAD~\cite{yao2024resad} train a GAD model with few-shot normal images as prompts through image- and patch-level in-context residual learning.  However, merely referring to the distance from normal distribution requires sufficient normal samples from the target domain to cover possible normal patterns and mitigate performance disturbance caused by normal diversity. This limits their application performance in common real-world scenarios with data scarcity and normal diversity.

\subsection{Contrastive Learning}
Contrastive learning aims to learn discriminative embeddings by pulling together similar samples while pushing apart dissimilar ones. Early works such as~\cite{schroff2015facenet,Yuan_2020_CVPR_Workshops} introduced anchor-positive-negative triplets to enforce a margin between positive and negative pairs. More recent self-supervised approaches~\cite{he2020momentum,wang2024restoring} leverage extensive data augmentations to maintain consistency across different views of the same image, while supervised approaches use class labels to structure the embedding space~\cite{shu2026adversarial}. 
\section{Method}\label{sec:method}
\subsection{Overview}
Unlike existing CLIP-based generalist anomaly detection methods, which either rely on task-agnostic textual prompts~\cite{jeong2023winclip,zhouanomalyclip,cao2024adaclip} or perform one-class residual modeling with normal visual prompts~\cite{zhu2024toward,yao2024resad}, we propose a unified framework that uses \rev{normal-only, anomalous-only, or contrastive visual prompts} to construct task-specific dynamic prototypes and learn a contrastive embedding space for more flexible and robust anomaly reasoning. 
At inference, the pre-trained model $\mathcal{M}$ detects unseen anomaly patterns on novel tasks $T_{test}^{1..n}$ conditioned on the available visual prompts, which can be formulated as
\begin{equation}
\mathcal{M}(T_{test}^{i}, P) \rightarrow \mathbb{R},
\quad
T_{test}^{i}\notin T_{train}^{1..n},
\quad
P\in\{P_n,P_a,P_c\},
\end{equation}
where $T_{test}^{i}$ denotes the $i$-th unseen test task, $T_{train}^{1..n}$ denotes the set of training tasks, and $P$ represents the available visual prompts at test time. \rev{Normal-only prompting $P_n$ uses normal images. Anomalous-only prompting $P_a$ uses anomalous images paired with pixel-level masks. Contrastive prompting $P_c$ combines both types of inputs.} The outputs consist of both the image-level anomaly and the pixel-level anomaly map.

\begin{figure*}[t]
  \centering
   \includegraphics[width=0.98\linewidth]{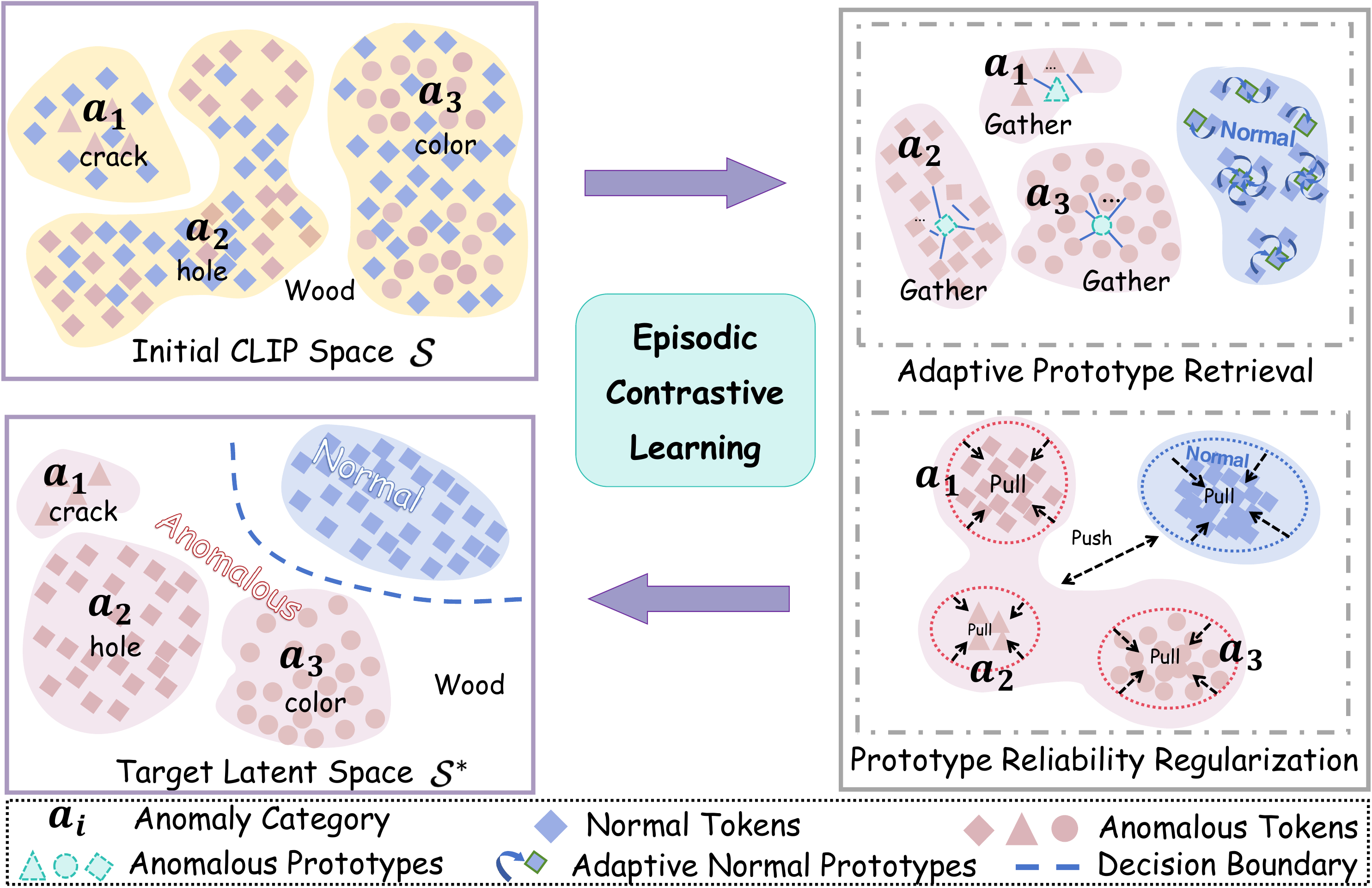}
   \caption{Conceptual illustration of the motivation of UniVAD. In the initial CLIP space $\mathcal{S}$, arbitrary normal and anomalous prompt token pairs cannot be directly used as the classification prototype for query tokens. We dynamically select the prototype for the query token (DPM) and learn the latent space $\mathcal{S}^{*}$ by supervising these predictions. Besides, we apply CPC to explicitly enforce intra-cluster compactness and inter-cluster separation of normal and anomalous token embeddings in $\mathcal{S}^{*}$ to \rev{improve prototype reliability for task-specific anomaly detection}.
   }
   \label{fig:concept}
   \vspace{-4mm}
\end{figure*}
\paragraph{Motivation}
Figure~\ref{fig:concept} illustrates how UniVAD builds prototypes from visual prompt tokens. In the original CLIP~\cite{radford2021learning} space $\mathcal{S}$ (upper left), normal tokens are scattered and anomalous tokens form fragmented clusters. An arbitrary pair of prompt tokens can therefore be unreliable as classification prototypes for a query token~\cite{zhouanomalyclip}.
We adapt CLIP to a latent space $\mathcal{S}^{*}$, where we dynamically construct normal and anomalous prototypes for each image or patch query token (upper right) and supervise their scores with image labels and pixel masks.
To make \rev{prototypes built from few prompt examples} more representative, we introduce the Compact Prototype Constraint (CPC, lower right). CPC encourages normal and anomalous token embeddings to form compact, separated clusters within each task~\cite{yeh2022decoupled}, yielding the latent space shown at lower left. We use episodic training~\cite{vinyals2016matching,snell2017prototypical} to \rev{improve generalization to unseen tasks}.

\begin{figure*}[t]
  \centering
   \includegraphics[width=1\linewidth]{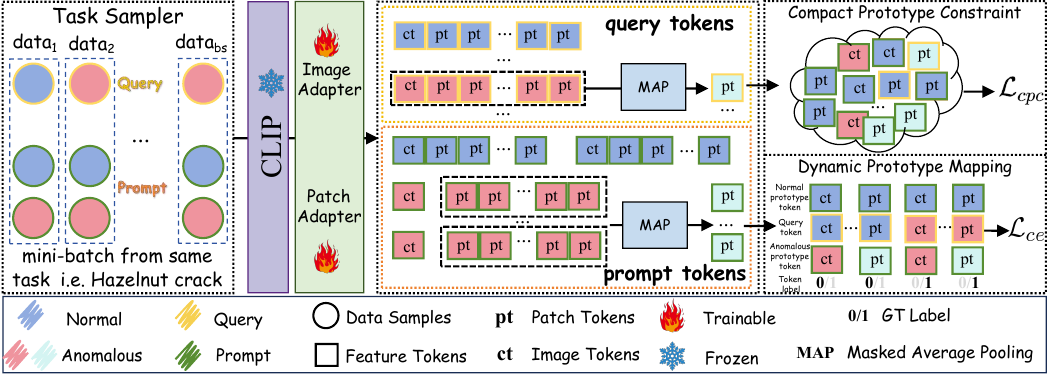}
   \caption{Episodic training in UniVAD. Each episode contains balanced query samples and contrastive prompts from one anomaly task. Frozen CLIP and trainable image and patch adapters encode the samples. Dynamic Prototype Mapping (DPM) scores query tokens against normal and anomalous prototypes. The Compact Prototype Constraint (CPC) groups normal and anomalous tokens to promote within-class compactness and between-class separation.
   }
   \label{fig:overview}
\end{figure*}
\subsection{Overview of Proposed UniVAD}
Figure~\ref{fig:overview} shows how UniVAD maps the CLIP space $\mathcal{S}$ to $\mathcal{S}^{*}$ using image and patch adapters, DPM, and CPC. Each episode uses image labels and pixel masks to supervise query predictions. \rev{The full framework for contrastive prompting is introduced} in Sec.~\ref{subsec:cp}, followed by the unilateral prompting variants in Sec.~\ref{subsec:ss}.
\subsection{UniVAD with Contrastive Prompts}
\label{subsec:cp}
\begin{figure*}[t]
  \centering
   \includegraphics[width=0.98\linewidth]{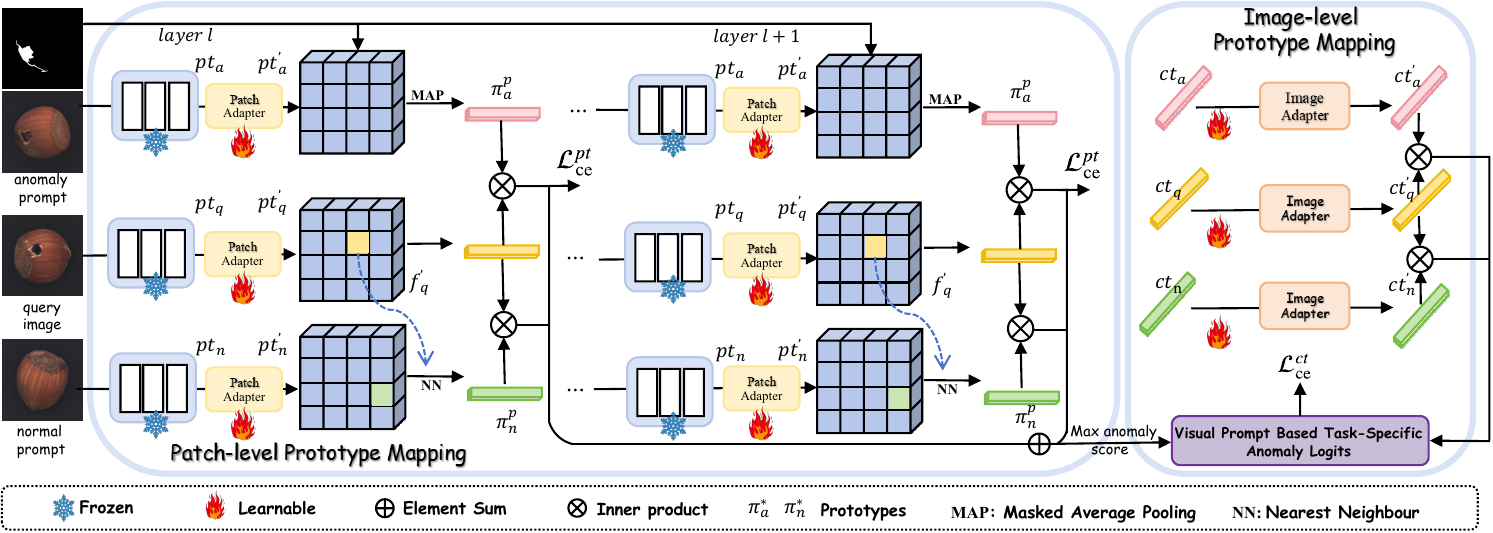}
   \caption{Illustration of Dynamic Prototype Mapping (DPM). We employ a frozen pretrained CLIP encoder and extract multi-level feature layers with index $l \in \{6,12,18,24\}$ to provide the initial feature space. Learnable image- and patch-token adapters are then trained to project visual prompts into a latent space, where dynamic and robust prototypes are constructed for anomaly classification.
   }
   \label{fig:dpm}
\end{figure*}

\paragraph{\textbf{Image and Patch Adapter}}
We map CLIP tokens into the latent space $\mathcal{S}^{*}$ using image and patch adapters. Each adapter uses a multilayer perceptron (MLP) with two layers and a residual connection. For an intermediate-layer patch token $pt$ and a final-layer image token $ct$, the residual adapters compute the transformed tokens
\begin{align}
    pt^{\prime} = pt+\textit{MLP}(pt), ct^{\prime} = ct+\textit{MLP}(ct).
\end{align}
Adapters for image tokens and patch tokens do not share weights, while all patch tokens within the selected layers share the same adapter. 
\paragraph{\textbf{Dynamic Prototype Mapping}}
Figure~\ref{fig:dpm} shows how we assign prototypes from prompt tokens to queries in $\mathcal{S}^{*}$. To account for diverse normal patterns, the prototype for query patch $pt_q^{\prime}$ is the nearest normal prompt token in $pt_n^{\prime}$, given by
\begin{align}
    \label{eq:DPM}
     \pi_{n}^{p}&=  \textit{argmax}_{t \in {pt^{\prime}_n}}\langle pt_q^{\prime} ,t\rangle.
\end{align}
The logic of Eq.~\ref{eq:DPM} is that, given the diversity of normal patterns, as long as there exists a normal supporting prompt token with a high similarity to $pt_q^{\prime}$, $pt_q^{\prime}$ is likely to be a normal token. On the other hand, since internal regions of anomalies may not always exhibit strong anomalous semantics, for instance, a large crack in a hazelnut might contain low-frequency, homogeneous textures. As a result, directly using the nearest anomalous feature may lead to a less representative anomalous prototype. We therefore use masked average pooling (MAP) to summarize the anomalous prompt tokens $pt^{\prime}_a$ within the mask $M_a$. The resulting anomalous patch prototype is given by
\begin{align}
      \pi_{a}^{p}&= \frac{\sum pt^{\prime}_a \circ M_a}{\sum M_a}.
\end{align}
For query image tokens, we directly use the image token adapted from a single pair of contrastive prompts as the classification prototypes: $(\pi_{n}^{i},\pi_{a}^{i})=(ct^{\prime}_n,ct^{\prime}_a)$.
Now, each image or patch query token is assigned prototypes $(\pi_n,\pi_a)$ from given prompts. \rev{The classification logits for query tokens $pt_q^{\prime}$ and $ct_q^{\prime}$ are their cosine similarities to prototypes $(\pi_n,\pi_a)$, denoted by $\langle \cdot,\cdot \rangle$.}
\begin{align} 
logits_p &= (<pt_q^{\prime},\pi_n^{p}>,<pt_q^{\prime},\pi_a^{p}>),\\
logits_i &= (<ct_q^{\prime},\pi_n^{i}>,<ct_q^{\prime},\pi_a^{i}>).
   \end{align}
We use two-class softmax cross-entropy for both image classification and pixel-level localization. Let $z=(z_n,z_a)$ be the logits for the normal and anomalous classes and let $y\in\{n,a\}$ be the ground-truth class. The classification loss is
\begin{equation}
    \label{eq:ce}
    \ell_{\mathrm{ce}}(z,y)=-\log\rev{\left(\frac{\exp(z_y)}{\sum_{c\in\{n,a\}}\exp(z_c)}\right)}.
\end{equation}
Image labels and query masks supervise image- and pixel-level predictions, respectively. One-class classification (OCC~\cite{edocc}) assigns higher scores to queries whose features deviate from the normal distribution represented by the reference images~\cite{zhu2024toward,yao2024resad}.
\begin{algorithm}[t]
\caption{Compact Prototype Constraint.}
\label{alg:train_step}
\begin{algorithmic}[1]

\STATE \textbf{Input:} Auxiliary training dataset $T_{train}^{1..n}$, iterations $t$, batch size $b$, frozen CLIP visual encoder $\phi$, trainable adapter $\theta$ (* denotes either global or local):
\FOR{$\text{iter} = 1 \ \text{to} \ t$}
\STATE $T \gets \text{SampleTask}(T_{train}^{1..n})$ \COMMENT{Sample a task from training set.}
\STATE $I_q,I_n,I_a,M_q,M_a \gets \text{SampleTripletBatch}(T)$ \COMMENT{Sample the anomaly type in $T$, construct the corresponding mini-batch $\mathcal{B}$ balanced for queries.}

\STATE $(ct, pt)_* \gets \theta(\phi(I_{*}))$ \COMMENT{Obtain global tokens $ct$ and local tokens $pt$ in target latent  space $\mathcal{S}^*$.}
\STATE $\mathcal{D}_n^{*} \gets \text{BatchNormalCollect}((ct, pt)_q, (ct, pt)_n)$  \COMMENT{Patch set from Eq.~\ref{eq:9}.}
\STATE $\mathcal{D}_a^{*} \gets \text{BatchAnomalousCollect}((ct, pt)_q, (ct, pt)_a)$  \COMMENT{Patch set from Eq.~\ref{eq:10}.}
\STATE $\mathcal{D}_a^{*}, \mathcal{D}_n^{*} \gets \text{Normalize}(\mathcal{D}_a^{*}, \mathcal{D}_n^{*})$ \COMMENT{Normalize tokens in each set.}
\STATE $\mathcal{L}_{cpc} \gets \text{Constraint}(\mathcal{D}_a^{*}, \mathcal{D}_n^{*})$  \COMMENT{Compute CPC loss as in Eq.~\ref{eq:cpc_final}.}
\STATE Update the trainable parameters using the joint objective in Eq.~\ref{eq:total}.
\ENDFOR
\end{algorithmic}
\end{algorithm}


\paragraph{\textbf{Compact Prototype Constraint}}
We collect adapted image tokens $ct^{\prime}$ and patch tokens $pt^{\prime}$ from the prompts and queries in each mini-batch. The normal and anomalous image token sets are $(\mathcal{D}_{n}^{ct}, \mathcal{D}_{a}^{ct})$. At the patch level, we collect normal tokens and use MAP to summarize the annotated anomalous regions. The patch token sets are
\begin{align}
    \mathcal{D}_{n}^{pt}&=\{pt_{n}^{\prime},~\textit{MS}(pt_{a}^{\prime},1-M_a),~\textit{MS}(pt_{q}^{\prime},1-M_q)\},
    \label{eq:9}\\
    \mathcal{D}_{a}^{pt}&=\{~\textit{MAP}(pt_{a}^{\prime},M_a),~\textit{MAP}(pt_{q}^{\prime},M_q)\},
    \label{eq:10}
\end{align}
where \textit{MS} selects the patch tokens indicated by the input mask.
Following the hard example mining strategy in OHEM~\cite{shrivastava2016training}, we focus optimization on ambiguous prototype relations exhibiting weak intra-class compactness or insufficient inter-class separation. 
We use the minimum within-class similarity and maximum between-class similarity to identify the hardest pairs for this regularization. The resulting CPC loss is
\begin{equation}
\label{eq:cpc_final}
\mathcal{L}_{\mathrm{cpc}}= -\sum\min(
s_{intra}^{n}
+s_{intra}^{a}
-\lambda s_{inter},
\tau),
\end{equation}
where
\begin{align}
s_{intra}^{n} &= \min_{x^{\prime},x^{\prime\prime} \in \mathcal{D}^{*}_{n}}
\langle x^{\prime},x^{\prime\prime}\rangle,\\
s_{intra}^{a} &= \min_{x^{\prime},x^{\prime\prime} \in \mathcal{D}^{*}_{a}}
\langle x^{\prime},x^{\prime\prime}\rangle,\\
s_{inter} &= \max_{x^{\prime} \in \mathcal{D}^{*}_{n},x^{\prime\prime} \in \mathcal{D}^{*}_{a}}
\langle x^{\prime},x^{\prime\prime}\rangle.
\end{align}

Here, $\tau$ denotes the hard-mining truncation threshold, and $\lambda$ balances intra-/inter-class regularization.
\paragraph{\textbf{Episodic training}}
To mimic real-world in-context inference and improve task generalization, we adopt episodic training~\cite{vinyals2016matching,snell2017prototypical}. Specifically, each training iteration samples an anomaly task $T \in T_{train}^{1..n}$ and constructs an independent episode composed of disjoint support prompts and query samples. For each task, we randomly build a balanced query set containing both normal and anomalous samples with diverse anomaly patterns, while simultaneously selecting normal and anomalous samples as task-specific prompts.
Let $I$ and $M$ denote the input image and corresponding anomaly mask, respectively. Subscripts $q$, $n$, and $a$ refer to query, normal, and anomalous samples. We write the mini-batch of query and prompt tuples as
\begin{align}
\mathcal{B} = {(I_q,I_n,I_a,M_q,M_a)}^{bs}, \quad \text{where } \mathcal{B} \sim T,\; T \sim T_{train}^{1..n},
\end{align}
where $bs$ denotes the batch size and $\sim$ denotes random sampling.
By continuously alternating support--query compositions across diverse anomaly tasks, the model is forced to learn transferable prototype-relative geometric relationships rather than task-specific classification semantics. This episodic optimization regularizes the latent embedding space into a task-agnostic metric structure, enabling stronger cross-task generalization and improved robustness to unseen anomalies \rev{across supported prompt configurations}.
\subsection{UniVAD with Unilateral Prompts}
\label{subsec:ss}
Building on the complete framework with contrastive prompts, we extend the architecture with minimal modifications to support unilateral prompts and introduce two variants under different settings: GAD with normal-only examples, and GAD with anomalous-only examples. Given that the availability of visual prompt data at test time is often uncertain in practice, this unified architecture enhances the flexibility of GAD applications by accommodating diverse settings while fully exploiting the guiding potential of accessible visual samples.
\paragraph{UniVAD with Anomalous-Only Prompts}
\rev{In anomalous-only prompting, the model receives an anomalous reference image and its pixel-level mask. With only an anomalous image prototype available, the logits for both image-level classes are}
 \begin{equation} 
logits_i = (1-<ct_q^{\prime},\pi_a>,<ct_q^{\prime},\pi_a>).
\end{equation}
Please note that we only modify the normal prototype mapping for query image tokens. The prototype mapping for patch tokens remains unchanged, except that $(p_n,p_a)$ are from the same prompt sample.
For CPC, we collect normal patch tokens outside the masks in the prompts and queries. The normal patch token set is
\begin{align}
    \mathcal{D}_{n}^{pt}&=\{\textit{MS}(pt_{a}^{\prime},1-M_a),~\textit{MAP}(pt_{a}^{\prime},1-M_a),~\textit{MAP}(pt_{q}^{\prime},1-M_q)\}.
\end{align}
 Meanwhile, for $\mathcal{D}_{n}^{ct}$, we only use the query samples that are normal within the mini-batch. With these modifications, our proposed UniVAD still effectively detects unseen anomalies with anomalous-only test-time visual prompts. 
\paragraph{UniVAD with Normal-Only Prompts}
At inference, the logits for query token $t_q^{\prime}$ depend on its similarity to the normal prototype $\pi_n$ and take the form
 \begin{equation} 
logits = (<t_q^{\prime},\pi_n>,1-<t_q^{\prime},\pi_n>), \quad t_q^{\prime} \in \{pt_q^{\prime}, ct_q^{\prime}\}.
\label{eq:15}
\end{equation}
The computation of the normal prototype $\pi_n$ remains consistent with that in the complete framework.
For \rev{the compact prototype constraint}, the anomalous patch set is
\begin{align}
    \mathcal{D}_{a}^{pt}&=\{~\textit{MAP}(pt_{q}^{\prime},M_q)\}.
    \label{eq:16}
\end{align}
For anomalous sample token sets $\mathcal{D}_{a}^{ct}$, we only use the query samples that are anomalous within the mini-batch $\mathcal{B}$. With these modifications, our UniVAD still works effectively under the commonly adopted normal visual-prompted GAD setting.
\subsection{Training and Inference}
\label{subsec:train_and_infer}
The training objective combines image- and pixel-level cross-entropy with the corresponding CPC terms
\begin{equation}
    \label{eq:total}
    \mathcal{L}_{\mathrm{total}} =
    \mathcal{L}_{\mathrm{ce}}^{pt}
    + \lambda_1\mathcal{L}_{\mathrm{ce}}^{ct}
    + \lambda_2\mathcal{L}_{\mathrm{cpc}}^{pt}
    + \lambda_3\mathcal{L}_{\mathrm{cpc}}^{ct}.
\end{equation}
We obtain $\mathcal{L}_{\mathrm{ce}}^{ct}$ by averaging Eq.~\ref{eq:ce} over query images. For $\mathcal{L}_{\mathrm{ce}}^{pt}$, we apply the same loss to the visual and textual score maps at each selected feature layer using the query masks. We average over query pixels and sum the visual and textual losses across feature layers. The weights $\lambda_1$, $\lambda_2$, and $\lambda_3$ control the contributions of image classification and the two CPC terms.
In the inference phase, we calculate the anomaly scores of patch and image tokens based on their similarity to task-specific anomaly prototypes, and add them to the task-agnostic anomaly score from our baseline~\cite{zhouanomalyclip} as the predicted anomaly detection and localization results. Following~\cite{zhu2024toward,yao2024resad}, we add the maximum patch score to the image score. Gaussian filtering smooths pixel-level maps.

\section{Experiments}\label{sec:experiment}
\label{sec:exp}
\subsection{Experimental Setup}
\paragraph{\textbf{Datasets and Metrics}}
\rev{The industrial datasets are MVTec~AD~\cite{bergmann2019mvtec}, VisA~\cite{zou2022spot}, BTAD~\cite{mishra2021vt}, MPDD~\cite{9631567}, and SDD~\cite{Tabernik2019JIM}. The medical detection datasets include BrainMRI and HeadCT~\cite{salehi2021multiresolution}, along with Br35H~\cite{HamadaBr35h}. For these datasets, we randomly select one normal prompt per task and share it across methods in the normal-only setting. We add a randomly selected anomalous sample to form contrastive prompts. On four medical localization datasets without normal samples (ISIC~\cite{codella2018skin}, ClinicDB~\cite{clinicdb2015}, ColonDB~\cite{colondb2015}, and TN3K~\cite{tn3k2021}), we use a single anomalous prompt.}
Unless stated otherwise, we report mean performance over three runs with randomly sampled prompts. \rev{We evaluate image-level anomaly detection using the area under the receiver operating characteristic curve (AUROC) and the area under the precision--recall curve (AUPRC)~\cite{zhu2024toward,yao2024resad,huang2022registration}. Following AnomalyCLIP~\cite{zhouanomalyclip}, we evaluate pixel-level anomaly localization using AUROC and the area under the per-region overlap curve (AUPRO).}
\paragraph{\textbf{Baselines and Protocol}}
\rev{The ZSAD baselines are} WinCLIP~\cite{jeong2023winclip}, AnomalyCLIP~\cite{zhouanomalyclip}, and AdaCLIP~\cite{cao2024adaclip}. \rev{The normal-prompted GAD baselines are} InCTRL~\cite{zhu2024toward} and ResAD~\cite{yao2024resad}. We adopt three prompt settings: contrastive, normal-only, and anomalous-only prompts. Since these settings correspond to different practical scenarios and provide different levels of task-specific information, they are evaluated independently. For contrastive prompting, we compare UniVAD with ZSAD and existing normal-prompted GAD methods, as no prior method supports paired normal-anomalous prompts. Under the anomalous-only prompt setting, we compare UniVAD with ZSAD and general visual-prompt-based segmentation methods SegGPT~\cite{wang2023seggpt} and DINOv~\cite{Li_2024_CVPR}. 
\rev{We also compare UniVAD with FSAD methods, including} PatchCore~\cite{roth2022towards}, DRA~\cite{ding2022catching}, WinCLIP~\cite{jeong2023winclip}, and PromptAD~\cite{li2024promptad}\rev{, using the same task-specific visual references.}  

\subsection{Implementation Details}
\begin{table*}[t]
  \centering
  \caption{Image-level anomaly detection \textit{AUROC/AUPRC} comparison under the single-pair contrastive visual prompts setting. The best results are highlighted in \textbf{bold}.}
  \resizebox{1\linewidth}{!}{
   \setlength{\tabcolsep}{10pt}
    \begin{tabular}{c|ccc|ccc}
    \toprule
    \toprule
    \multicolumn{1}{c|}{\multirow{2}[4]{*}{Datasets}} & \multicolumn{3}{c|}{ZSAD Methods} & \multicolumn{3}{c}{Visual Prompt Based GAD } \\
\cmidrule{2-7}    
& \multicolumn{1}{c}{\begin{tabular}{@{}c@{}}WinCLIP\\ CVPR2023\end{tabular}} & \multicolumn{1}{c}{\begin{tabular}{@{}c@{}}AnomalyCLIP\\ ICLR2024\end{tabular}} & \multicolumn{1}{c}{\begin{tabular}{@{}c@{}}AdaCLIP\\ ECCV2024\end{tabular}} & \multicolumn{1}{|c}{\begin{tabular}{@{}c@{}}InCTRL\\ CVPR2024\end{tabular}} & \multicolumn{1}{c}{\begin{tabular}{@{}c@{}}ResAD\\ NeurIPS2024\end{tabular}} & \multicolumn{1}{c}{\begin{tabular}{@{}c@{}}UniVAD\\ Ours\end{tabular} } \\
    \midrule
    
     \multicolumn{7}{c}{Industrial AD Datasets} \\
        \cmidrule{1-7}
     MVTec~AD &  91.8~/~96.5 & 91.5~/~96.2  &  89.2~/~92.2 & 93.2~/~95.2  & 84.6~/~87.2 & \textbf{94.4}~/~\textbf{97.3}\\
     VisA & 78.1~/~81.2 & 82.1~/~85.4  & 85.8~/~87.1  & 83.1~/~85.2  & 75.9~/~78.3& \textbf{87.0}~/~\textbf{89.0}    \\
     BTAD &  55.3~/~56.1 &  88.3~/~87.3 &  88.6~/~89.4 & 88.3~/~89.6  &\textbf{92.8}~/~\textbf{93.3}  & 92.7~/~93.2   \\
     
    MPDD & 46.1~/~49.6  & 77.0~/~\textbf{82.0}  & 76.0~/~79.8  & 72.2~/~75.4  & 67.4~/~70.2 &\textbf{77.5}~/~81.4  \\
    SDD & 54.4~/~51.8  & 84.7~/~80.0  & 78.9~/~77.6  & 85.8~/~83.5 & 57.7~/~56.9 &\textbf{87.4}~/~\textbf{85.5} \\
    \cmidrule{1-7}
     \multicolumn{7}{c}{Medical AD Datasets} \\
    \cmidrule{1-7}
    BrainMRI & 64.2~/~66.5  & 90.3~/~92.2  &  85.6~/~88.0  &  87.8~/~90.3 & 65.4~/~68.7 &\textbf{97.6}~/~\textbf{99.4}  \\
    HeadCT &64.4~/~68.1   & 93.0~/~91.6  & 85.6~/~89.3 & 81.7~/~85.2  & 64.4~/~67.9 & \textbf{93.8}~/~\textbf{98.5}  \\
    Br35H & 81.3~/~85.7  & 94.6~/~94.7  & 80.6~/~83.4 &  86.6~/~87.4 & 90.1~/~93.5   & \textbf{98.2}~/~\textbf{99.8} \\
    \cmidrule{1-7}
    \rowcolor{gray!20} Mean & 67.0~/~69.4  & 87.7~/~88.7  & 83.8~/~85.9  &  84.8~/~86.5 &74.8~/~77.0 &\textbf{91.1}~/~\textbf{93.0}  \\
    \bottomrule
    \bottomrule
    \end{tabular}%
    }
  \label{tab:normal_auroc}%
\end{table*}%

\begin{table*}[t]
  \centering
 \caption{Pixel-level generalist anomaly localization \rev{\textit{AUROC/AUPRO}} comparison under the single-pair contrastive prompt setting. The best results are highlighted in \textbf{bold}. InCTRL$^{\dagger}$ denotes our extension of the original InCTRL with multi-layer residual maps and text--patch similarity for anomaly localization.}
  \resizebox{1\linewidth}{!}{
  \setlength{\tabcolsep}{10pt}
    \begin{tabular}{c|ccc|cc|c}
    \toprule
    \toprule
    \multicolumn{1}{c|}{\multirow{2}[4]{*}{Datasets}} & \multicolumn{3}{c|}{ZSAD Methods} & \multicolumn{3}{c}{Visual Prompt Based GAD } \\
\cmidrule{2-7}    
& \multicolumn{1}{c}{\begin{tabular}{@{}c@{}}WinCLIP\\ CVPR2023\end{tabular}} & \multicolumn{1}{c}{\begin{tabular}{@{}c@{}}AnomalyCLIP\\ ICLR2024\end{tabular}} & \multicolumn{1}{c}{\begin{tabular}{@{}c@{}}AdaCLIP\\ ECCV2024\end{tabular}} & \multicolumn{1}{|c}{\begin{tabular}{@{}c@{}}InCTRL$^{\dagger}$\\ CVPR2024\end{tabular}} & \multicolumn{1}{c|}{\begin{tabular}{@{}c@{}}ResAD\\ NeurIPS2024\end{tabular}} & \multicolumn{1}{c}{\begin{tabular}{@{}c@{}}UniVAD\\ Ours\end{tabular} } \\
    \midrule
\multicolumn{7}{c}{Industrial AD Datasets} \\
\cmidrule{1-7}
MVTec~AD &  85.1~/~76.3 & 91.1~/~81.4  &  88.7~/~79.2 & 93.6~/~86.4  & 93.2~/~85.7 & \textbf{94.8}~/~\textbf{89.6}\\
VisA & 79.6~/~72.1 & 95.5~/~87.0  & 95.5~/~84.6  & 95.1~/~88.0  & 95.6~/~88.2& \textbf{96.1}~/~\textbf{90.3}    \\
BTAD &  66.7~/~60.2 &  94.2~/~74.8 &  92.1~/~72.5 & 95.8~/~74.7  &96.2~/~75.9  & \textbf{97.2}~/~\textbf{77.6}  \\
MPDD & 64.8~/~58.6  & 96.5~/~88.7  & 96.1~/~86.3  & 95.6~/~87.6  & 95.1~/~89.4 &\textbf{97.3}~/~\textbf{91.5}  \\
SDD & 61.7~/~54.2  & 90.6~/~67.8  & 78.2~/~63.1  & 80.5~/~68.4  & 82.1~/~71.3 &\textbf{95.5}~/~\textbf{78.5} \\
\cmidrule{1-7}
\multicolumn{7}{c}{Medical AD Datasets} \\
\cmidrule{1-7}
BrainMRI & 68.3~/~81.2  & 96.9~/~88.5  &  96.7~/~87.1  & 78.2~/~89.3  & 79.3~/~90.4 &\textbf{97.6}~/~\textbf{92.7}  \\
HeadCT &77.1~/~83.5   & 96.4~/~89.1  & \textbf{97.2}~/~\textbf{92.3} & 76.5~/~89.0  & 77.1~/~90.0 & 96.9~/~92.0  \\
Br35H & 76.3~/~84.1  & 96.1~/~89.7  & 95.2~/~88.9 & 92.8~/~88.1  & 89.5~/~91.2   &\textbf{97.5}~/~\textbf{93.1}  \\
\cmidrule{1-7}
\rowcolor{gray!20} Mean & 72.5~/~71.3  & 94.7~/~83.4  & 92.5~/~81.8  & 88.5~/~83.9  &88.5~/~85.3 &\textbf{96.6}~/~\textbf{88.2}  \\
    \bottomrule
    \bottomrule
    \end{tabular}%
    }
  \label{tab:normal_ap}%
\end{table*}%
\begin{table}[t]
\caption[Image-level anomaly detection with two prompt images per method]{\rev{Image-level anomaly detection (AUROC/AUPRC) with two test-time prompt images per method. \textit{N} denotes a normal image and \textit{A} an anomalous image with its pixel-level mask. In the 2\textit{N} comparison, InCTRL and UniVAD share the same prompt images. The best result for each metric in each column is shown in \textbf{bold}.}}
\centering
\resizebox{1\columnwidth}{!}{
\begin{tabular}{c|cccccccc>{\columncolor{gray!20}}c}
\toprule
\toprule
Datasets   & MVTec~AD  & VisA & BTAD & MPDD & SDD & BrainMRI & HeadCT & Br35H & Average \\
\midrule
InCTRL (2\textit{N}) & 94.0~/~96.7 &86.7~/~86.8&87.9~/~76.6&76.1~/~76.6&85.6~/~84.6&90.4~/~97.5&85.9~/~94.2&88.8~/~98.7&86.9~/~89.0  \\
\rev{UniVAD (1\textit{N}+1\textit{A})} &\textbf{94.4}~/~\textbf{97.3} &\textbf{87.0}~/~\textbf{89.0}&\textbf{92.7}~/~\textbf{93.2}&\textbf{77.5}~/~\textbf{81.4}&\textbf{87.4}~/~\textbf{85.5}&\textbf{97.6}~/~\textbf{99.4}&93.8~/~\textbf{98.5}&\textbf{98.2}~/~\textbf{99.8}&\textbf{91.1}~/~\textbf{93.0} \\
\rev{UniVAD (2\textit{N})} & \rev{94.1 / 96.8} & \rev{86.8 / 88.2} & \rev{92.5 / 93.0} & \rev{77.2 / 80.0} & \rev{87.0 / 85.2} & \rev{95.0 / 97.8} & \rev{\textbf{94.8} / 96.5} & \rev{95.1 / 98.8} & \rev{90.3 / 92.0} \\
\bottomrule
\bottomrule
\end{tabular}
}
\label{tab:compare_inctrl}%
\end{table}
\begin{figure}[t]
  \centering
   \includegraphics[width=1\linewidth]{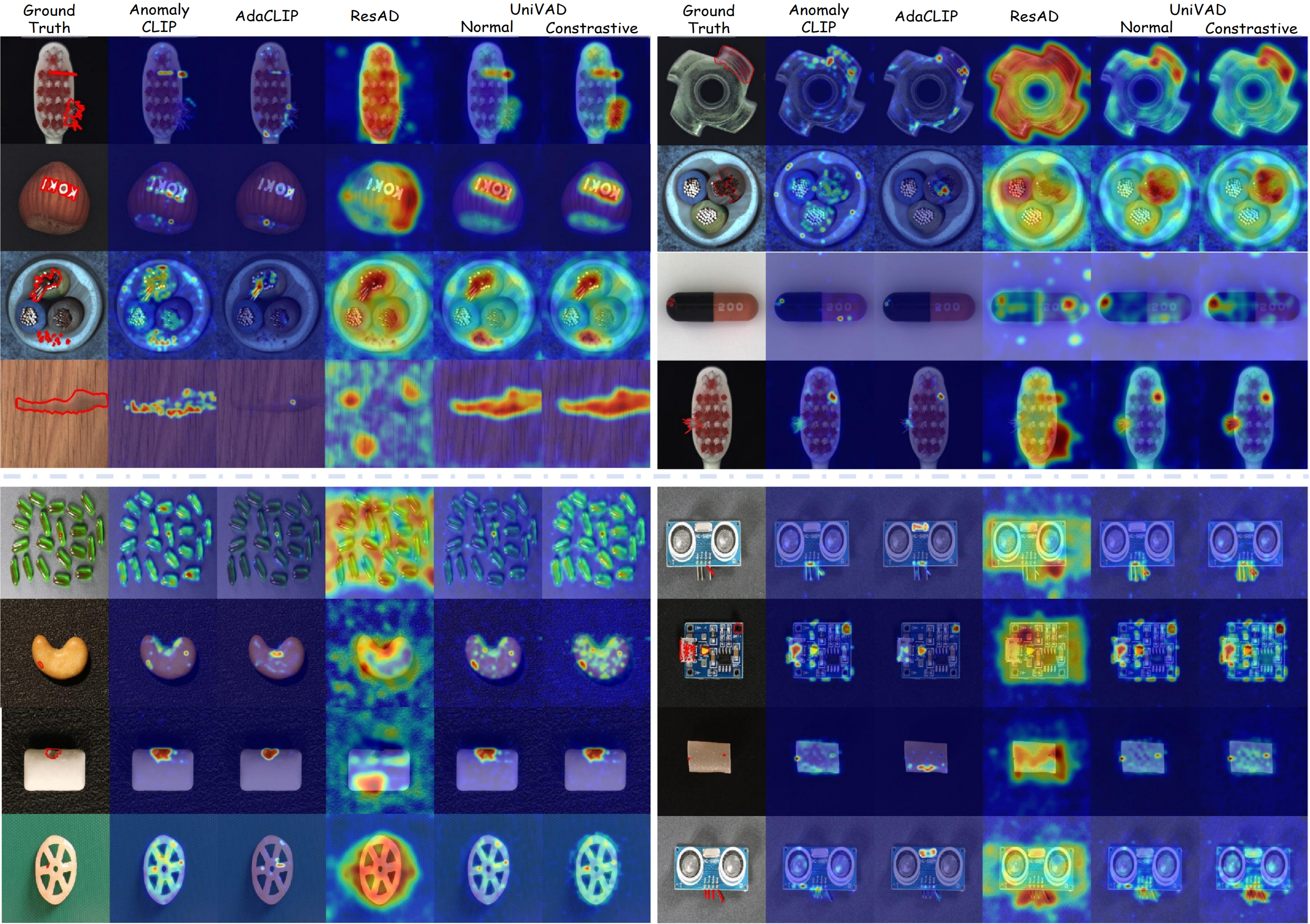}
   \caption{Visualization comparison of unseen anomaly localization on MVTec~AD (top) and VisA (bottom) datasets with normal and contrastive prompts.}
   \label{fig:vis_mvtec_visa}
\end{figure}
\begin{figure*}[!ht]
  \centering
   \includegraphics[width=1\linewidth]{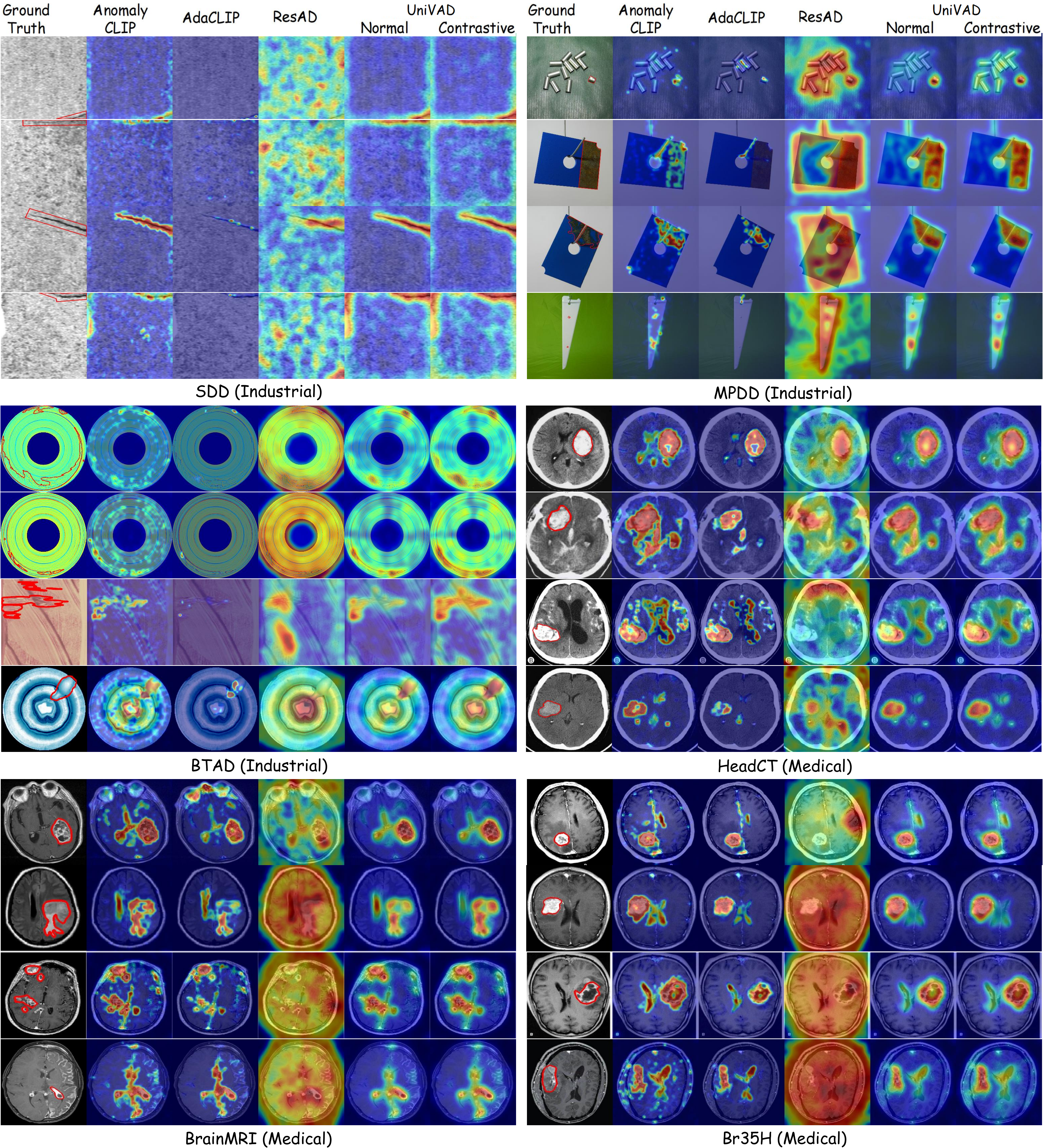}
   \caption{Additional pixel-level unseen anomaly detection visualizations across six datasets spanning industrial and medical domains. UniVAD is uniformly trained on the MVTec~AD dataset and employs either 1-shot normal or contrastive samples as visual prompts during testing. Compared with existing methods, UniVAD demonstrates superior qualitative performance.}
   \label{fig:vis_al}
\end{figure*}
\begin{table}[ht]
  \centering
  \caption{Image- and pixel-level AUROC comparison of GAD with 1-shot and 4-shot normal prompts. \rev{The best image- and pixel-level AUROCs within each setting are shown in \textcolor{cvprblue}{blue} for 1-shot and \textcolor{cvprpink}{pink} for 4-shot.}}
  \resizebox{1.0\linewidth}{!}{
    \begin{tabular}{c|cccccccc}
    \toprule
    \toprule
    \multicolumn{1}{c|}{\multirow{2}[4]{*}{Datasets}}& \multicolumn{1}{c}{WinCLIP} & \multicolumn{1}{c}{AnomalyCLIP} & \multicolumn{2}{c}{InCTRL} & \multicolumn{2}{c}{ResAD} & \multicolumn{2}{c}{UniVAD} \\
\cmidrule{2-9}    \multicolumn{1}{c|}{} & \multicolumn{1}{c}{zero-shot} & \multicolumn{1}{c}{zero-shot} & \multicolumn{1}{c}{1-shot} & \multicolumn{1}{c}{4-shot} & \multicolumn{1}{c}{1-shot} & \multicolumn{1}{c}{4-shot} & \multicolumn{1}{c}{1-shot} & \multicolumn{1}{c}{4-shot} \\
    \midrule
    MVTec AD & 91.8~/~85.1   & 91.5~/~91.1  &\textcolor{cvprblue}{\textbf{93.2}}~/~-   & \textcolor{cvprpink}{\textbf{94.5}}~/~-  & 84.6~/~93.2  & 90.5~/~95.7  &92.1~/~\textcolor{cvprblue}{\textbf{95.0}}   &93.2~/~\textcolor{cvprpink}{\textbf{96.1}}  \\
    VisA &78.1~/~79.6   & 82.1~/~95.5  &83.1~/~-   & 87.7~/~-  &75.9~/~95.6   & 86.2~/~97.4  & 
    \textcolor{cvprblue}{\textbf{84.7}}~/~\textcolor{cvprblue}{\textbf{96.2}}  & \textcolor{cvprpink}{\textbf{87.9}}~/~\textcolor{cvprpink}{\textbf{97.7}} \\
    BTAD & 55.3~/~66.7  & 88.3~/~94.2  & 88.3~/~-  & 91.2~/~-  & \textcolor{cvprblue}{\textbf{92.8}}~/~96.2
  & \textcolor{cvprpink}{\textbf{95.6}}~/~97.6  &91.5~/~\textcolor{cvprblue}{\textbf{96.8}}
   &95.3~/~\textcolor{cvprpink}{\textbf{97.8}}  \\
    MPDD & 46.1~/~64.8  & 77.0~/~96.5  & 72.2~/~-  & \textcolor{cvprpink}{\textbf{80.7}}~/~-  &  67.4~/~95.1 & 77.2~/~96.0&\textcolor{cvprblue}{\textbf{78.7}}~/~\textcolor{cvprblue}{\textbf{97.1}}
   & 79.1~/~\textcolor{cvprpink}{\textbf{97.4}} \\
     BrainMRI & 64.2~/~68.3  &93.0~/~96.9   & 87.8~/~-  & \textcolor{cvprpink}{\textbf{97.5}}~/~-   & 65.4~/~79.3
  & 72.4~/~85.3  & \textcolor{cvprblue}{\textbf{96.6}}~/~\textcolor{cvprblue}{\textbf{97.1}}
  & 97.4~/~\textcolor{cvprpink}{\textbf{97.7}}
 \\
    HeadCT &64.4~/~77.1   &93.0~/~96.4   & 81.7~/~-  & 93.3~/~-  & 64.4~/~77.1
  & 75.3~/~82.7  &\textcolor{cvprblue}{\textbf{94.6}}~/~\textcolor{cvprblue}{\textbf{96.3}}   & \textcolor{cvprpink}{\textbf{95.2}}~/~\textcolor{cvprpink}{\textbf{96.8}} \\
   \rowcolor{gray!20}Mean & 66.7~/~73.6 & 87.5~/~95.1  &84.4~/~- &90.8~/~- &75.1~/~89.4 &82.9~/~92.5 &\textcolor{cvprblue}{\textbf{89.7}}~/~\textcolor{cvprblue}{\textbf{96.4}} &\textcolor{cvprpink}{\textbf{91.4}}~/~\textcolor{cvprpink}{\textbf{97.3}}
 \\
    \bottomrule
    \bottomrule
    \end{tabular}%
    }
  \label{tab:normal_prompt}%
\end{table}%
\begin{figure*}[t]
  \centering
   \includegraphics[width=0.99\linewidth]{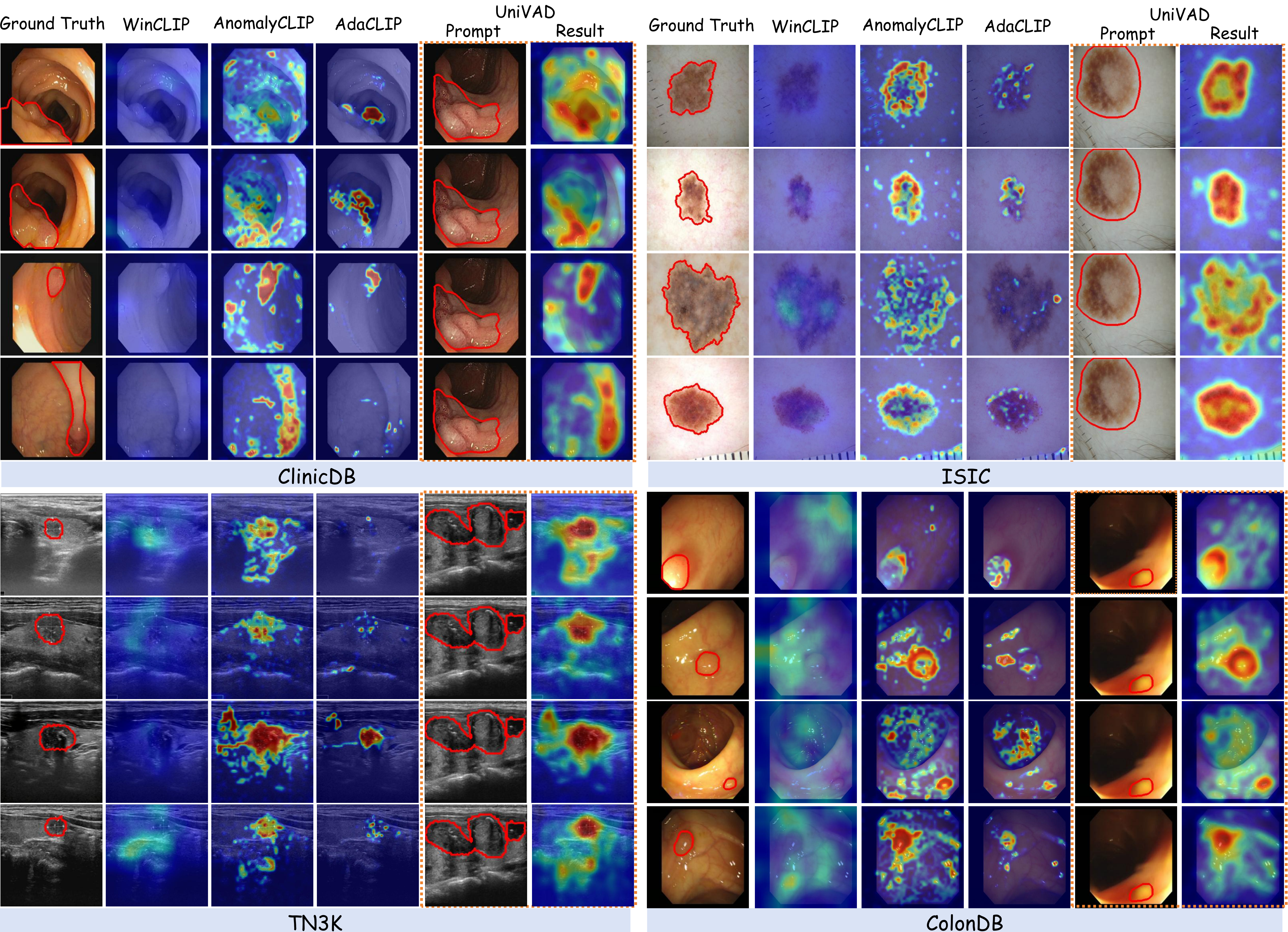}
   \caption{Qualitative comparisons of unseen anomaly localization with anomalous test-time visual prompts. We compare UniVAD with representative ZSAD methods on four medical anomaly localization datasets: ClinicDB (top-left), ISIC (top-right), TN3K (bottom-left), and ColonDB (bottom-right).}
   \label{fig:vis_al_a}
\end{figure*}
\begin{figure}[ht]
  \centering
  \setstretch{1.5}
  \captionsetup{font+={stretch=1.5}}
  \begin{minipage}[t]{0.5\linewidth}
    \vspace{0pt}
    \centering
      \captionof{table}{Unseen anomaly localization comparison (AUROC/AUPRO) with one anomalous visual prompt. We compare our method with visual prompt-based general semantic segmentation methods and zero-shot anomaly detection methods.}
      \label{tab:anomaly_prompt}
      \renewcommand{\arraystretch}{1.2}
      \resizebox{1\linewidth}{!}{
      \begin{tabular}{c|cccc}
           \toprule
    \toprule
    Datasets & \multicolumn{1}{c}{SegGPT} & \multicolumn{1}{c}{AdaCLIP} & \multicolumn{1}{c}{AnomalyCLIP}  &\multicolumn{1}{c}{UniVAD } \\
    \midrule
    ISIC & 73.2~/~65.1 & 88.0~/~72.3 & 89.7~/~78.4 & \textbf{94.5~/~83.8} \\
ClinicDB & 68.5~/~54.2 & 82.3~/~67.5 & 82.9~/~67.8 & \textbf{88.9~/~74.9}  \\
ColonDB & 67.1~/~56.4 & 81.7~/~73.9 & 81.9~/~71.3& \textbf{87.5~/~76.3} \\
TN3K & 62.3~/~38.7 & 77.5~/~48.2 & 81.5~/~50.4 & \textbf{85.5~/~54.9} \\ 
    \rowcolor{gray!20} Mean & 67.8~/~53.6 & 82.4~/~65.5 & 84.0~/~67.0 & \textbf{89.1}~/~\textbf{72.5} \\
    \bottomrule
    \bottomrule
      \end{tabular}}
  \end{minipage}\hfill
  \begin{minipage}[t]{0.49\linewidth}
    \vspace{0pt}
    \centering
    \includegraphics[width=0.9\linewidth]{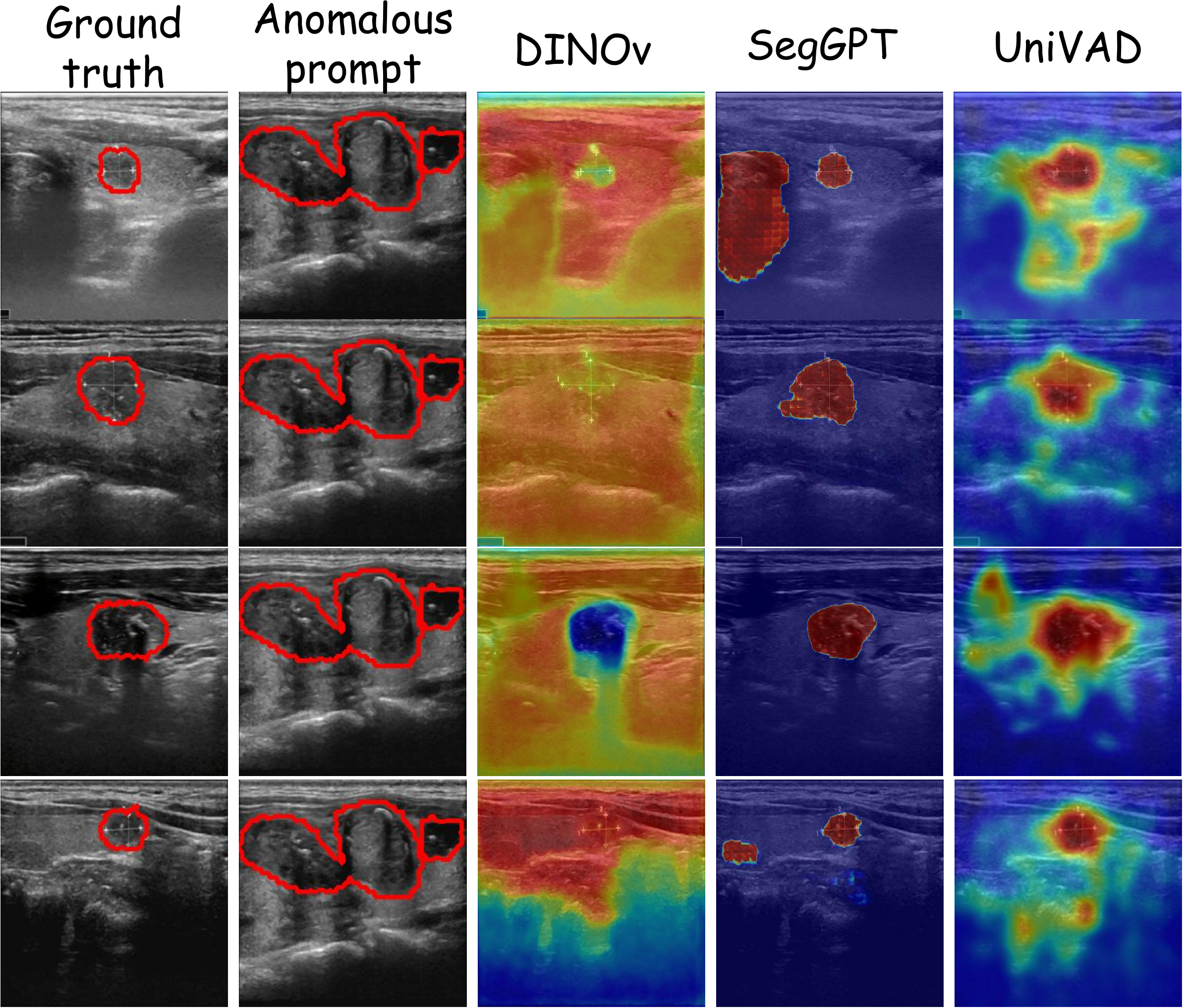}
    \caption{Unseen anomaly localization comparison with DINOv and SegGPT on TN3K.}
    \label{fig:example}
  \end{minipage}
\end{figure}
We follow AnomalyCLIP~\cite{zhouanomalyclip} and adopt the frozen CLIP ViT-L/14@336px backbone with the same learnable text prompts.
\rev{Following the cross-dataset protocol of AnomalyCLIP~\cite{zhouanomalyclip} and FiLo~\cite{gu2024filo}, we train on the official VisA test split for evaluation on MVTec AD and on the official MVTec AD test split for VisA and the other target datasets. Auxiliary supervision uses image-level normal and anomalous labels and pixel-level anomaly masks. For each target evaluation, we use the weights from the final epoch of source training. We exclude all target-domain images and their annotations from auxiliary training. Target training samples are excluded from parameter updates, text prompt learning, and normal reference bank construction. At inference, we keep these weights fixed and use designated target prompts and any associated masks only to construct prototypes.} Following~\cite{ding2022catching}, \rev{we exclude the designated visual prompt images from the target-domain evaluation set for every prompt-based method.}

Input images are resized to $518\times518$, and patch features are extracted from transformer layers with indices of [6,12,18,24].
Only the visual adapters and textual embeddings are optimized with the cross-entropy and CPC objective in Eq.~\ref{eq:total}. We train UniVAD with Adam~\cite{adam} using learning rates of $1\times10^{-4}$ for the patch adapter and $1\times10^{-3}$ for other learnable parameters. CosineAnnealingLR~\cite{cosineannealinglr} is adopted, and the model is trained for $5$ epochs with $300$ randomly sampled tasks and a batch size of 8 per epoch. We set $\tau=0$, $\lambda_1=0.1$, $\lambda_2=1\times10^{-4}$, and $\lambda_3=1\times10^{-3}$.

During inference, pixel-level anomaly scores are computed by averaging the confidence scores from text prompts and visual prompts. For image-level prediction, we aggregate the visual-prompt score and the maximum pixel-level anomaly score. Gaussian smoothing with $\sigma=4$ is further applied to the generated anomaly maps. All experiments are run on a single NVIDIA RTX 3090 GPU with 24 GB of memory.
\subsection{Main Results}
\paragraph{\textbf{Detecting Unseen Anomaly with Contrastive Prompts}}
We first evaluate UniVAD under the GAD setting with contrastive prompts, where a single pair of normal and anomalous samples from the target task is provided as test-time visual prompts. Experiments are conducted on eight industrial and medical datasets, and the image- and pixel-level results are reported in Tab.~\ref{tab:normal_auroc} and Tab.~\ref{tab:normal_ap}, respectively.

UniVAD improves \rev{mean image-level AUROC by 3.4 percentage points and mean pixel-level AUROC by 1.9 percentage points over AnomalyCLIP}, the strongest baseline by mean AUROC at both levels. Figure~\ref{fig:vis_mvtec_visa} illustrates the localization gains on MVTec AD and VisA, where UniVAD recovers more complete anomalous regions.

\begin{figure}[!t]
  \centering
   \includegraphics[width=1\linewidth]{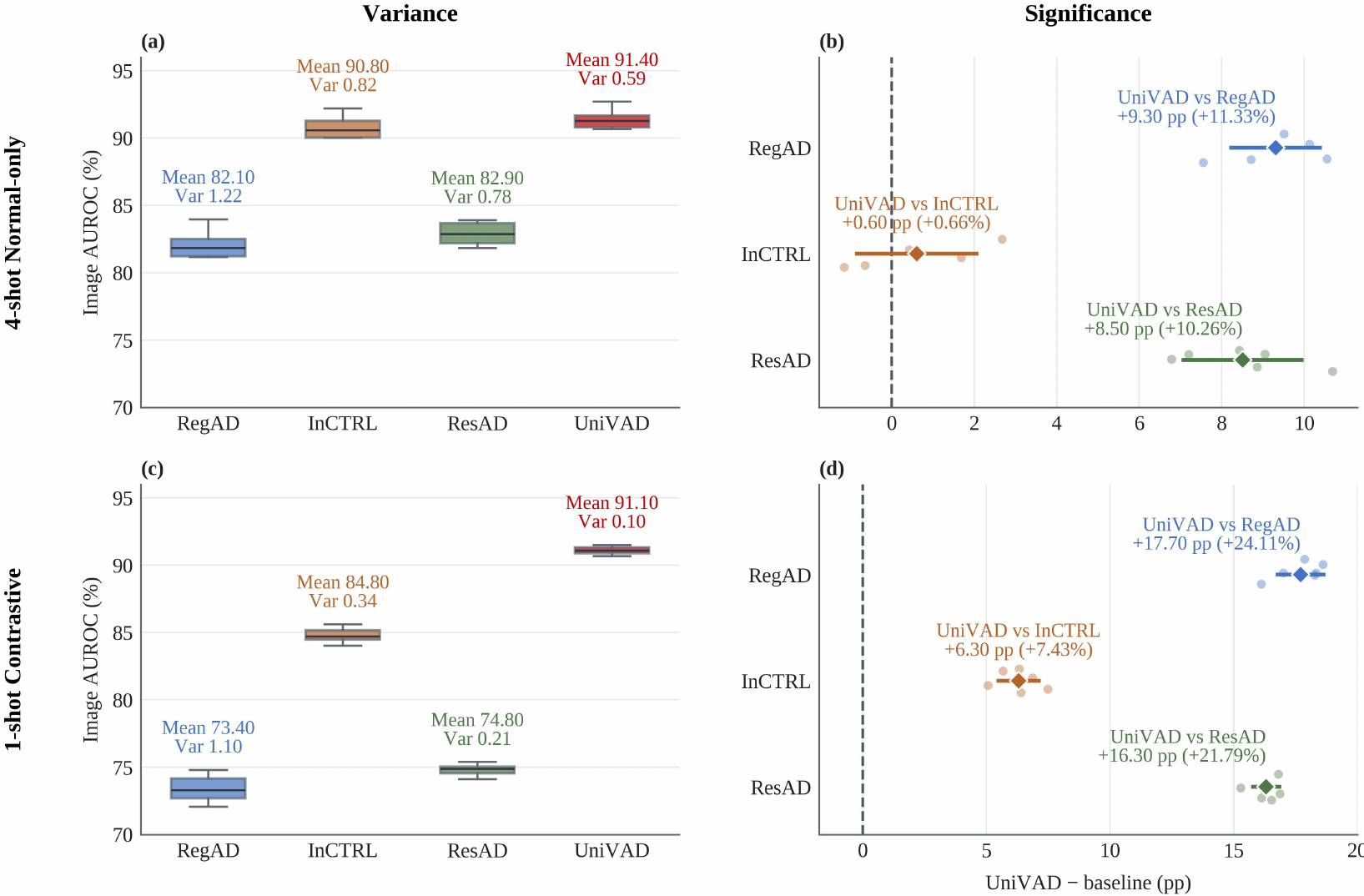}
   \caption{\rev{Variability and paired differences in image-level AUROC across six prompt groups per setting. The top row uses four normal prompts. In the bottom row, UniVAD uses one normal and one anomalous prompt, while RegAD, InCTRL, and ResAD use normal prompts. For each group and method, we take the unweighted mean of image-level AUROC across the eight benchmark datasets. Panels a and c show group scores together with the sample mean and variance for each method. Panels b and d show UniVAD minus each baseline in percentage points. Dots show within-group differences and diamonds indicate their mean. The bars show two-sided 95\% paired $t$ confidence intervals for the mean of the six differences. The dashed lines mark zero difference. The percentages report gains relative to the respective baseline means.}}
   \label{fig:prompt_sensitivity}
\end{figure}

\begin{samepage}
\paragraph[Comparison at a Fixed Prompt Count]{\rev{Comparison at a Fixed Prompt Count}}
\rev{Table~\ref{tab:compare_inctrl} compares image-level detection with two test-time prompt images per method. Under matched normal-only prompting, UniVAD (2\textit{N}) attains a mean AUROC/AUPRC of 90.3/92.0, compared with 86.9/89.0 for InCTRL (2\textit{N}), and scores higher on both metrics across all eight datasets. At the same image count, the contrastive configuration of UniVAD (1\textit{N}+1\textit{A}) reaches 91.1/93.0. Relative to UniVAD (2\textit{N}), its AUPRC is higher on all eight datasets, while its AUROC on HeadCT decreases from 94.8 to 93.8.}

\end{samepage}
\paragraph{\textbf{Detecting Unseen Anomaly with Normal-Only Prompts}}
Existing methods use only a few-shot set of normal samples as a unilateral visual prompt. We further align this common setting and compare UniVAD's unseen anomaly detection performance with current SOTA methods. With minor modifications as Eq.~\ref{eq:15} and Eq.~\ref{eq:16}, our proposed UniVAD supports unseen anomaly detection with test-time normal-only visual prompts. Table~\ref{tab:normal_prompt} includes the zero-shot baselines in both shot settings. With one normal prompt, UniVAD improves mean image- and pixel-level AUROC over the runner-up, AnomalyCLIP, by 2.2 and 1.3 percentage points, respectively. With four normal prompts, UniVAD leads InCTRL by 0.6 percentage points in mean image-level AUROC and AnomalyCLIP by 2.2 points in mean pixel-level AUROC. We provide additional qualitative comparisons of unseen anomaly localization with normal test-time visual prompts in Fig.~\ref{fig:vis_al}, together with the results under the contrastive prompt setting.
\paragraph{\textbf{Unseen Anomaly Detection with Anomalous-Only Prompts}} Considering that in some tasks no normal samples are available, existing GAD methods relying solely on normal-only prompts become inapplicable. UniVAD introduces a new capability, general anomaly detection with anomalous prompts, which enables more flexible applicability in practical scenarios. We compare with ZSAD methods on medical anomaly localization datasets ISIC~\cite{codella2018skin}, ClinicDB~\cite{clinicdb2015}, ColonDB~\cite{colondb2015} and TN3K~\cite{tn3k2021} that possess this feature. We report pixel-level AUROC/AUPRO results in Tab.~\ref{tab:anomaly_prompt} and provide qualitative localization results in Fig.~\ref{fig:vis_al_a}. Using only a single anomalous sample as a test-time prompt, \rev{UniVAD improves the dataset-averaged pixel-level AUROC and AUPRO over AnomalyCLIP by 5.1 and 5.5 percentage points, respectively}.
Figure~\ref{fig:example} compares UniVAD with the visual prompt-based segmentation methods DINOv and SegGPT on TN3K. DINOv fails to effectively interpret the anomaly information specified by the prompt masks, resulting in substantial localization errors, while SegGPT suffers from excessive false positives. In contrast, UniVAD produces more accurate and complete anomaly maps that closely match the ground truth.
\paragraph{\textbf{Comparison against FSAD methods}}  We further compare UniVAD with FSAD methods, which require training or fine-tuning on target-domain data using a few normal or anomalous samples. In contrast, UniVAD follows a one-model-for-all paradigm and performs inference on unseen domains without any target-domain training or adaptation. We evaluate four representative FSAD methods under different few-shot settings, including normal-sample~\cite{roth2022towards,jeong2023winclip,li2024promptad} and anomalous-sample~\cite{ding2022catching} based approaches, on four datasets (Tab.~\ref{tab:vsfsad}). All three UniVAD variants outperform PromptAD, the strongest FSAD baseline, in mean image- and pixel-level AUROC. Contrastive prompting yields the highest means, exceeding PromptAD by 5.3 and 1.4 percentage points, respectively. Normal-only prompting ranks second on both metrics, with the contrastive configuration ahead by 1.4 percentage points at the image level and 0.1 at the pixel level.
\begin{table*}[t]
  \centering
  \caption{Image~/~pixel-level \textit{AUROC} comparison with FSAD methods with the same 1-shot normal or anomalous sample.  The best and second best results are highlighted with \textbf{bold} and \underline{underline}, respectively. }
  \resizebox{1\textwidth}{!}{
    \begin{tabular}{c|cccc|ccc}
    \toprule
    \toprule
    \multicolumn{1}{c|}{\multirow{1}[1]{*}{Datasets}}  & \multicolumn{1}{c}{\rev{PatchCore}} & \multicolumn{1}{c}{DRA} & WinCLIP & PromptAD  & \makecell{UniVAD\\(normal)}  & \makecell{UniVAD\\(anomalous)} & \makecell{UniVAD\\(contrastive)} \\
    \cmidrule{1-8}
    MVTec~AD  &84.3~/~92.1   &80.0~/~- & 77.1~/~86.2 & \underline{92.3}~/~\underline{94.8}   & 92.1~/~\textbf{95.0} & 85.2~/~91.4 &\textbf{94.4}~/~\underline{94.8}\\
    VisA &78.1~/~92.6   &74.1~/~- &69.6~/~89.7 & \underline{85.7}~/~\textbf{96.2}   & 84.7~/~\textbf{96.2}& 83.7~/~96.0&\textbf{87.0}~/~\underline{96.1}\\
    BrainMRI  &  78.8~/~83.0  & 75.5~/~- &59.8~/~81.3 &  85.4~/~93.5   &96.6~/~97.1 &\underline{96.7}~/~\underline{97.5}&\textbf{97.6}~/~\textbf{97.6}\\
    Br35H &  80.9~/~87.9  & 65.5~/~- &60.1~/~79.5 &  92.7~/~96.0   & \underline{98.1}~/~\underline{97.3}&97.9~/~97.2 &\textbf{98.2}~/~\textbf{97.5}\\
    \rowcolor{gray!20} Mean & 80.5~/~88.9   & 73.8~/~- &66.7~/~84.2 &   89.0~/~95.1  &\underline{92.9}~/~\underline{96.4}  &90.9~/~95.5 &\textbf{94.3}~/~\textbf{96.5} \\
    \bottomrule
    \bottomrule
    \end{tabular}
    }
     \label{tab:vsfsad}
\end{table*}%
\paragraph[Variability and Significance Across Prompt Groups]{\rev{Variability and Significance Across Prompt Groups}}
\rev{Figure~\ref{fig:prompt_sensitivity} reports variability and paired comparisons across six randomly sampled prompt groups per setting. Within each group, the visual-prompt methods shared the reference draw for each object category and were scored on the same query images after excluding the designated references. UniVAD has the lowest sample variance of image-level AUROC in both settings, at 0.59 squared percentage points with four normal prompts and 0.10 with a contrastive pair. Against InCTRL, the strongest baseline, the mean gains with four normal prompts and a contrastive pair are 0.60 and 6.30 percentage points, with 95\% confidence intervals from $-0.89$ to 2.10 and from 5.40 to 7.20, respectively. The intervals against RegAD and ResAD lie above zero in both settings.}
\subsection{Ablation Study}
\label{Sec:ablation}
\begin{figure*}[t]
\centering
\setstretch{1.5}
\captionsetup{font+={stretch=1.5}}
\begin{minipage}[t]{0.49\textwidth}
\vspace{0pt}
\centering
\captionof{table}{Framework ablation study. \rev{Mean AUROC averages the image- and pixel-level AUROCs.}}
\label{tab:ablation_module}
\resizebox{\linewidth}{!}{
\setlength{\tabcolsep}{3pt}
\begin{tabular}{cccccc}
\toprule
\toprule
Baseline & DPM$_g$ & DPM$_l$ & CPC &
\begin{tabular}{@{}c@{}}AUROC$_i$/\\AUROC$_p$\end{tabular} &
\begin{tabular}{@{}c@{}}\rev{Mean}\\\rev{AUROC}\end{tabular} \\
\midrule
\checkmark &  &  &  & 82.1~/~95.5 & \rev{88.80} \\
\checkmark & \checkmark &  &  & 83.7~/~95.5 & \rev{89.60} \\
\checkmark & \checkmark & \checkmark &  & \underline{85.7}~/~\textbf{96.2} & \rev{90.95} \\
\rowcolor{gray!20}
\checkmark & \checkmark & \checkmark & \checkmark & \textbf{87.0}~/~\underline{96.1} & \rev{\textbf{91.55}} \\
\bottomrule
\bottomrule
\end{tabular}
}
\end{minipage}
\hfill
\begin{minipage}[t]{0.49\textwidth}
\vspace{0pt}
\centering
\includegraphics[width=0.98\linewidth]{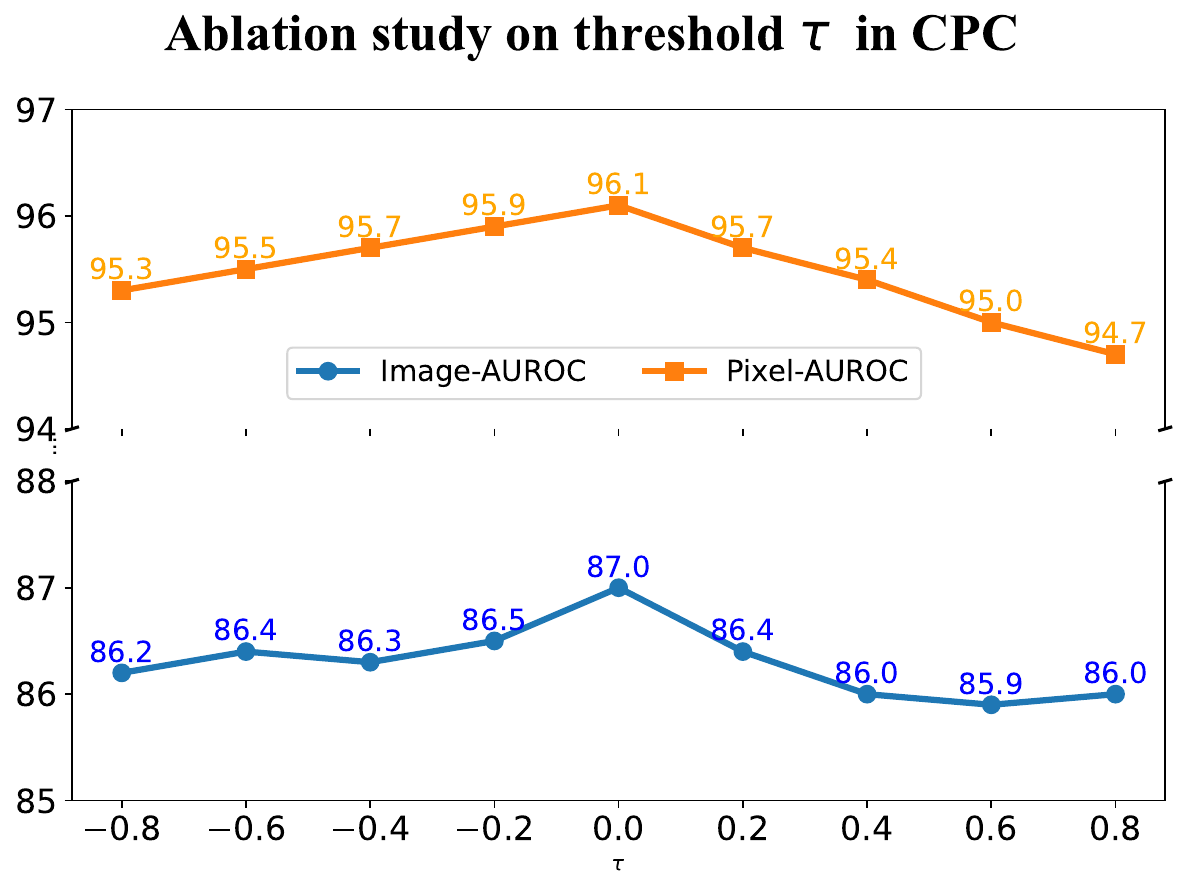}
\vspace{-4mm}
\captionof{figure}{Ablation study on  threshold $\tau$ in $\mathcal{L}_{cpc}$.}
\label{fig:tau}
\end{minipage}
\end{figure*}

To verify the contribution of different components, we compare the performance of variants of UniVAD with the same contrastive prompts on \rev{the VisA dataset}.
\paragraph{\textbf{Framework Design}}
\rev{Table~\ref{tab:ablation_module} reports the framework ablation.} Starting from AnomalyCLIP~\cite{zhouanomalyclip}, we add DPM$_g$ for image tokens, followed by DPM$_l$ for patch tokens. DPM$_l$ also contributes the maximum patch anomaly score to the image-level prediction. Finally, we add CPC to complete the model. \rev{Global DPM (DPM$_{g}$) improves image-level detection, and adding local DPM (DPM$_{l}$) improves both detection and localization. Together they account for most of the gain in Mean AUROC, raising it from 88.80 to 90.95. Adding CPC improves detection enough to offset a small drop in localization, giving the full model the highest Mean AUROC on VisA (91.55).}
\paragraph{\textbf{$\tau$ in CPC}}
To assess sensitivity to the CPC threshold $\tau$, we train each variant on the MVTec~AD source split and evaluate it on VisA. In Fig.~\ref{fig:tau}, the main setting of $\tau=0$ yields the highest image- and pixel-level AUROCs, 87.0\% and 96.1\%, respectively.

\begin{table*}[!t]
\centering
\caption{Ablation study on prompts and corresponding inference overhead. \rev{Mean AUROC averages the image- and pixel-level AUROCs.}}
\label{tab:ablation_prompt}
\setlength{\tabcolsep}{7pt}
\resizebox{1\textwidth}{!}{
\begin{tabular}{cccccccc}
\toprule
\toprule
\begin{tabular}{@{}c@{}}Baseline\\(Text Prompt)\end{tabular} &
\begin{tabular}{@{}c@{}}Normal\\Prompt\end{tabular} &
\begin{tabular}{@{}c@{}}Anomaly\\Prompt\end{tabular} &
\begin{tabular}{@{}c@{}}AUROC$_i$/\\AUROC$_p$\end{tabular} &
\begin{tabular}{@{}c@{}}\rev{Mean}\\\rev{AUROC}\end{tabular} &
\begin{tabular}{@{}c@{}}Time\\(ms/img)\end{tabular} &
\begin{tabular}{@{}c@{}}Memory\\(GB)\end{tabular} &
GFLOPs \\
\midrule
\checkmark &  &  & 82.1~/~95.5 & \rev{88.80} & 65.5 & 2.10 & 602.4 \\
 &  & \checkmark & 83.7~/~\underline{96.1} & \rev{89.90} & 135.7 & 2.10 & 1210.5 \\
 & \checkmark &  & 84.7~/~\textbf{96.2} & \rev{90.45} & 130.3 &2.10 & 1226.2  \\
 & \checkmark & \checkmark & \textbf{87.3}~/~95.7 & \rev{91.50} & 196.7 & 2.10 & 1749.5 \\
\rowcolor{gray!20}
\checkmark & \checkmark & \checkmark & \underline{87.0}~/~\underline{96.1} & \rev{\textbf{91.55}} & 205.4 & 2.12 & 1786.8 \\
\bottomrule
\bottomrule
\end{tabular}
}
\end{table*}
\begin{figure*}[!t]
  \centering
   \includegraphics[width=0.95\linewidth]{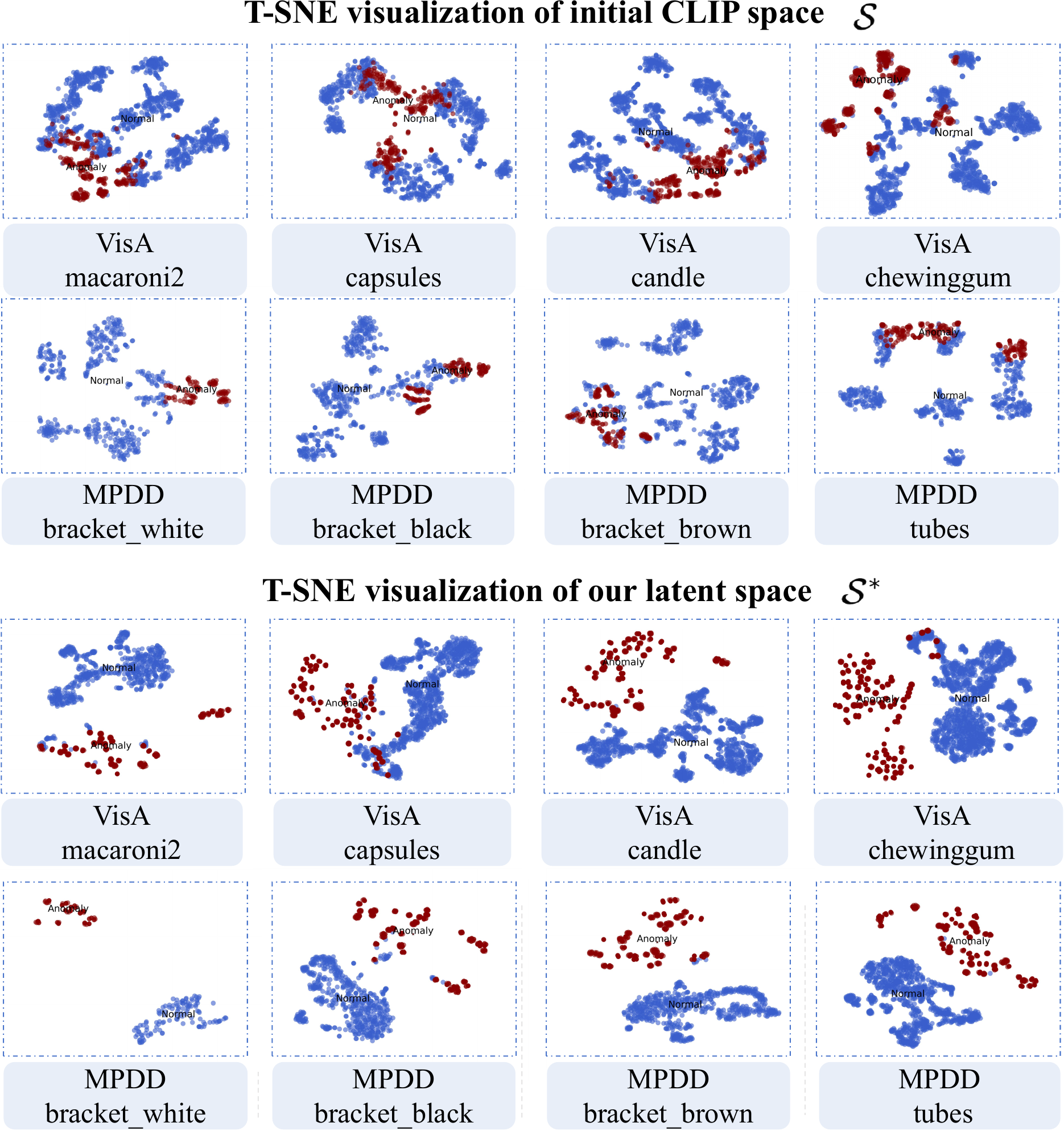}
   \caption{T-SNE visualization of local tokens from initial CLIP space $\mathcal{S}$ and our proposed UniVAD space $\mathcal{S}^*$. \textcolor{red}{Red} and \textcolor{blue}{blue} denote anomalous and normal, respectively. Our proposed DPM, along with CPC, enhances the feature's discriminability for general anomaly detection. }
   \label{fig:feature_vis}
\end{figure*}
\paragraph{\textbf{Different Visual Prompts}}
\rev{Table~\ref{tab:ablation_prompt} shows that pairing normal and anomalous visual prompts yields most of the gain in Mean AUROC over text alone, raising it from 88.80 to 91.50. The pair also outperforms either visual prompt alone on this metric. Adding text to the pair trades a 0.3-point drop in image-level AUROC for a 0.4-point gain in pixel-level AUROC. The full configuration achieves the highest Mean AUROC (91.55), a gain of just 0.05 percentage points over the contrastive visual pair.}

In terms of efficiency, the additional overhead mainly comes from extra visual prompt encoding by the frozen CLIP encoder, whereas DPM and CPC incur negligible cost. Consequently, inference time and GFLOPs increase approximately linearly with the number of prompt images, while GPU memory remains nearly constant. Even under the full setting, UniVAD requires only 205.4 ms per image and 2.12 GB GPU memory, demonstrating a favorable performance--efficiency trade-off.

\subsection{Latent Feature Visualization}
We visualize the original CLIP feature space and the adapted space $\mathcal{S}^{*}$ learned by UniVAD on two industrial datasets, as shown in Fig.~\ref{fig:feature_vis}, where blue and red points denote normal and anomalous features, respectively. In the original CLIP space, normal and anomalous features are highly mixed, hindering reliable discrimination. In contrast, $\mathcal{S}^{*}$ exhibits improved intra-class compactness and inter-class separability, leading to more robust anomaly discrimination, particularly for unseen anomaly categories.

\subsection[Limitations and Future Work]{\rev{Limitations and Future Work}}
Anomalous-only and contrastive prompting require pixel-level masks to construct anomaly prototypes, which adds annotation effort. \rev{In anomalous-only prompting, patches outside the mask serve as candidate normal references. Their usefulness depends on the mask covering the full anomaly and leaving patches that represent normal appearance. Large anomalies can leave mostly background and increase the risk of false positives. An incomplete mask can admit anomalous patches into the normal reference set and lower scores for similar query patches, leading to missed or under-segmented anomalies. Mask quality also affects the anomaly prototype. In MVTec~AD's Pill category, \textit{pill\_type} anomalies consist of small, disconnected regions scattered across a broad area. Pooling within a mask that encloses the affected area can mix their features with those of the intervening normal areas. Diffuse anomaly boundaries can lead to similar mixing. We observed weaker contrastive-prompt performance in some Pill cases and Tile \textit{rough} cases, where the anomaly prototype represented the query anomaly less reliably.} More robust feature pooling under coarse or incomplete masks could reduce the need to delineate each anomalous region precisely.

Like other visual-prompt-based GAD methods~\cite{zhu2024toward,yao2024resad}, UniVAD incurs additional inference cost compared with ZSAD methods~\cite{zhouanomalyclip,cao2024adaclip} because it encodes visual references. The frozen CLIP encoder accounts for most of this overhead, which grows with prompt count. More efficient reference encoding could reduce the added cost.
\section{Conclusion}\label{sec:conclusion}
In this work, we propose UniVAD, a novel framework for general anomaly detection (GAD) that leverages test-time visual prompts and flexibly adapts them to detect unseen anomalies across new tasks. \rev{UniVAD supports normal-only, anomalous-only, and contrastive prompts, with a pixel-level mask of the anomalous prompt.} To derive representative anomaly prototypes from \rev{these prompts}, we introduce dynamic prototype mapping (DPM) and compact prototype constraint (CPC), enabling the effective and generalizable construction of anomaly classification prototypes for both image-level and patch-level query tokens. Extensive experiments on 12 real-world datasets under diverse prompt settings demonstrate that UniVAD consistently outperforms existing GAD approaches, and even several FSAD baselines, in both anomaly detection and localization performance. These results highlight UniVAD as a versatile and robust solution, advancing the practical applicability of prompt-driven anomaly detection.
\section*{Acknowledgement}
This work is funded by the National Natural Science Foundation of China (Grant No. 62372223 and U24A20330), the Key R\&D Program of Xinjiang Uygur Autonomous Region (Grant No. 2025B03043-1), Nanjing University-China Mobile Communications Group Co., Ltd. Joint Institute, and Fundamental and Interdisciplinary Disciplines Breakthrough Plan of the Ministry of Education of China (No. JYB2025XD XM118).
\bibliographystyle{elsarticle-num}

\bibliography{references}

@String(CVPR= {IEEE Conf. Comput. Vis. Pattern Recog.})

@String(ICCV= {Int. Conf. Comput. Vis.})

@String(ECCV= {Eur. Conf. Comput. Vis.})

@String(ICLR = {Int. Conf. Learn. Represent.})

@String(PR   = {Pattern Recognition})

@String(CVPRW= {IEEE Conf. Comput. Vis. Pattern Recog. Worksh.})

@String(CVPR  = {CVPR})

@String(ICCV  = {ICCV})

@String(ECCV  = {ECCV})

@String(ICLR  = {ICLR})

@String(PR = {PR})

@String(CVPRW= {CVPRW})

@article{liu2026advancing,
  title={Advancing metallic surface defect detection via anomaly-guided pretraining on a large industrial dataset},
  author={Liu, Chuni and Li, Hongjie and Du, Jiaqi and Hou, Yangyang and Sun, Qian and Jin, Lei and Xu, Ke},
  journal={Pattern Recognition},
  pages={113788},
  year={2026},
  publisher={Elsevier}
}

@inproceedings{li2021cutpaste,
  title={Cutpaste: Self-supervised learning for anomaly detection and localization},
  author={Li, Chun-Liang and Sohn, Kihyuk and Yoon, Jinsung and Pfister, Tomas},
  booktitle={Proceedings of the IEEE/CVF Conference on Computer Vision and Pattern Recognition (CVPR)},
  pages={9664--9674},
  year={2021}
}

@inproceedings{zavrtanik2021draem,
  title={Draem-a discriminatively trained reconstruction embedding for surface anomaly detection},
  author={Zavrtanik, Vitjan and Kristan, Matej and Sko{\v{c}}aj, Danijel},
  booktitle={Proceedings of the IEEE/CVF International Conference on Computer Vision (ICCV)},
  pages={8330--8339},
  year={2021}
}

@inproceedings{deng2022anomaly,
  title={Anomaly detection via reverse distillation from one-class embedding},
  author={Deng, Hanqiu and Li, Xingyu},
  booktitle={Proceedings of the IEEE/CVF Conference on Computer Vision and Pattern Recognition (CVPR)},
  pages={9737--9746},
  year={2022}
}

@inproceedings{tien2023revisiting,
  title={Revisiting reverse distillation for anomaly detection},
  author={Tien, Tran Dinh and Nguyen, Anh Tuan and Tran, Nguyen Hoang and Huy, Ta Duc and Duong, Soan and Nguyen, Chanh D Tr and Truong, Steven QH},
  booktitle={Proceedings of the IEEE/CVF Conference on Computer Vision and Pattern Recognition (CVPR)},
  pages={24511--24520},
  year={2023}
}

@inproceedings{roth2022towards,
  title={Towards total recall in industrial anomaly detection},
  author={Roth, Karsten and Pemula, Latha and Zepeda, Joaquin and Sch{\"o}lkopf, Bernhard and Brox, Thomas and Gehler, Peter},
  booktitle={Proceedings of the IEEE/CVF Conference on Computer Vision and Pattern Recognition (CVPR)},
  pages={14318--14328},
  year={2022}
}

@inproceedings{jeong2023winclip,
  title={Winclip: Zero-/few-shot anomaly classification and segmentation},
  author={Jeong, Jongheon and Zou, Yang and Kim, Taewan and Zhang, Dongqing and Ravichandran, Avinash and Dabeer, Onkar},
  booktitle={Proceedings of the IEEE/CVF Conference on Computer Vision and Pattern Recognition (CVPR)},
  pages={19606--19616},
  year={2023}
}

@inproceedings{zhouanomalyclip,
  title={AnomalyCLIP: Object-agnostic Prompt Learning for Zero-shot Anomaly Detection},
  author={Zhou, Qihang and Pang, Guansong and Tian, Yu and He, Shibo and Chen, Jiming},
  booktitle={Proceedings of the International Conference on Learning Representations (ICLR)},
  year={2024},
    pages={19606--19616}
}

@inproceedings{cao2024adaclip,
  title={AdaCLIP: Adapting CLIP with Hybrid Learnable Prompts for Zero-Shot Anomaly Detection},
  author={Cao, Yunkang and Zhang, Jiangning and Frittoli, Luca and Cheng, Yuqi and Shen, Weiming and Boracchi, Giacomo},
  booktitle={Proceedings of the European Conference on Computer Vision (ECCV)},
  pages={1837--1842},
  year={2024},
  organization={Springer}
}

@inproceedings{zhu2024toward,
  title={Toward generalist anomaly detection via in-context residual learning with few-shot sample prompts},
  author={Zhu, Jiawen and Pang, Guansong},
  booktitle={Proceedings of the IEEE/CVF Conference on Computer Vision and Pattern Recognition (CVPR)},
  pages={17826--17836},
  year={2024}
}

@inproceedings{li2024promptad,
  title={Promptad: Learning prompts with only normal samples for few-shot anomaly detection},
  author={Li, Xiaofan and Zhang, Zhizhong and Tan, Xin and Chen, Chengwei and Qu, Yanyun and Xie, Yuan and Ma, Lizhuang},
  booktitle={Proceedings of the IEEE/CVF Conference on Computer Vision and Pattern Recognition (CVPR)},
  pages={16838--16848},
  year={2024}
}

@inproceedings{radford2021learning,
  title={Learning transferable visual models from natural language supervision},
  author={Radford, Alec and Kim, Jong Wook and Hallacy, Chris and Ramesh, Aditya and Goh, Gabriel and Agarwal, Sandhini and Sastry, Girish and Askell, Amanda and Mishkin, Pamela and Clark, Jack and others},
  booktitle={Proceedings of the International Conference on Machine Learning (ICML)},
  pages={8748--8763},
  year={2021},
  organization={PMLR}
}

@inproceedings{sheynin2021hierarchical,
  title={A hierarchical transformation-discriminating generative model for few shot anomaly detection},
  author={Sheynin, Shelly and Benaim, Sagie and Wolf, Lior},
  booktitle={Proceedings of the IEEE/CVF International Conference on Computer Vision (ICCV)},
  pages={8495--8504},
  year={2021}
}

@inproceedings{huang2022registration,
  title={Registration based few-shot anomaly detection},
  author={Huang, Chaoqin and Guan, Haoyan and Jiang, Aofan and Zhang, Ya and Spratling, Michael and Wang, Yan-Feng},
  booktitle={Proceedings of the European Conference on Computer Vision (ECCV)},
  pages={303--319},
  year={2022},
  organization={Springer}
}

@inproceedings{ding2022catching,
  title={Catching both gray and black swans: Open-set supervised anomaly detection},
  author={Ding, Choubo and Pang, Guansong and Shen, Chunhua},
  booktitle={Proceedings of the IEEE/CVF Conference on Computer Vision and Pattern Recognition (CVPR)},
  pages={7388--7398},
  year={2022}
}

@inproceedings{HamadaBr35h,
  title={Br35h: Brain tumor detection 2020},
  author={A. Hamada.},
  booktitle={https://www.kaggle.com/ datasets/ahmedhamada0/brain-tumor-detection},
  year={2021},
  organization={Kaggle}
}

@inproceedings{mishra2021vt,
  title={VT-ADL: A vision transformer network for image anomaly detection and localization},
  author={Mishra, Pankaj and Verk, Riccardo and Fornasier, Daniele and Piciarelli, Claudio and Foresti, Gian Luca},
  booktitle={Proceedings of the IEEE International Symposium on Industrial Electronics (ISIE)},
  pages={01--06},
  year={2021},
  organization={IEEE}
}

@inproceedings{bergmann2019mvtec,
  title={MVTec AD--A comprehensive real-world dataset for unsupervised anomaly detection},
  author={Bergmann, Paul and Fauser, Michael and Sattlegger, David and Steger, Carsten},
  booktitle={Proceedings of the IEEE/CVF Conference on Computer Vision and Pattern Recognition (CVPR)},
  pages={9592--9600},
  year={2019}
}

@inproceedings{zou2022spot,
  title={Spot-the-difference self-supervised pre-training for anomaly detection and segmentation},
  author={Zou, Yang and Jeong, Jongheon and Pemula, Latha and Zhang, Dongqing and Dabeer, Onkar},
  booktitle={Proceedings of the European Conference on Computer Vision (ECCV)},
  pages={392--408},
  year={2022},
  organization={Springer}
}

@INPROCEEDINGS{9631567,
  author={Jezek, Stepan and Jonak, Martin and Burget, Radim and Dvorak, Pavel and Skotak, Milos},
  booktitle={2021 13th International Congress on Ultra Modern Telecommunications and Control Systems and Workshops (ICUMT)}, 
  title={Deep learning-based defect detection of metal parts: evaluating current methods in complex conditions}, 
  year={2021},
  pages={66-71}
}

@article{Tabernik2019JIM,
  title={Segmentation-based deep-learning approach for surface-defect detection},
  author={Tabernik, Domen and {\v{S}}ela, Samo and Skvar{\v{c}}, Jure and Sko{\v{c}}aj, Danijel},
  journal={Journal of Intelligent Manufacturing},
  pages={759--776},
  year={2020},
  publisher={Springer}
}

@inproceedings{salehi2021multiresolution,
  title={Multiresolution knowledge distillation for anomaly detection},
  author={Salehi, Mohammadreza and Sadjadi, Niousha and Baselizadeh, Soroosh and Rohban, Mohammad H and Rabiee, Hamid R},
  booktitle={Proceedings of the IEEE/CVF Conference on Computer Vision and Pattern Recognition (CVPR)},
  pages={14902--14912},
  year={2021}
}

@article{liu2026entropy,
  title={Entropy-Increasing Linear Attention for Multi-class Unsupervised Anomaly Detection},
  author={Liu, Tongtong and Gao, Hongxia and Tan, Yuxuan and Li, Jinpeng and Zhao, Jinhui},
  journal={Pattern Recognition (PR)},
  pages={113089},
  year={2026},
  publisher={Elsevier}
}

@inproceedings{xie2022clims,
  title={Clims: Cross language image matching for weakly supervised semantic segmentation},
  author={Xie, Jinheng and Hou, Xianxu and Ye, Kai and Shen, Linlin},
  booktitle={Proceedings of the IEEE/CVF Conference on Computer Vision and Pattern Recognition (CVPR)},
  pages={4483--4492},
  year={2022}
}

@article{zavrtanik2021reconstruction,
  title={Reconstruction by inpainting for visual anomaly detection},
  author={Zavrtanik, Vitjan and Kristan, Matej and Sko{\v{c}}aj, Danijel},
  journal={Pattern Recognition (PR)},
  volume={112},
  pages={107706},
  year={2021},
  publisher={Elsevier}
}

@inproceedings{jiang2024trex2,
  title={T-rex2: Towards generic object detection via text-visual prompt synergy},
  author={Jiang, Qing and Li, Feng and Zeng, Zhaoyang and Ren, Tianhe and Liu, Shilong and Zhang, Lei},
  booktitle={Proceedings of the European Conference on Computer Vision (ECCV)},
  pages={38--57},
  year={2025},
  organization={Springer}
}

@InProceedings{Li_2024_CVPR,
    author    = {Li, Feng and Jiang, Qing and Zhang, Hao and Ren, Tianhe and Liu, Shilong and Zou, Xueyan and Xu, Huaizhe and Li, Hongyang and Yang, Jianwei and Li, Chunyuan and Zhang, Lei and Gao, Jianfeng},
    title     = {Visual In-Context Prompting},
    booktitle = {Proceedings of the IEEE/CVF Conference on Computer Vision and Pattern Recognition (CVPR)},
    month     = {June},
    year      = {2024},
    pages     = {12861-12871}
}

@inproceedings{schroff2015facenet,
  title={Facenet: A unified embedding for face recognition and clustering},
  author={Schroff, Florian and Kalenichenko, Dmitry and Philbin, James},
  booktitle={Proceedings of the IEEE Conference on Computer Vision and Pattern Recognition (CVPR)},
  pages={815--823},
  year={2015}
}

@InProceedings{Yuan_2020_CVPR_Workshops,
author = {Yuan, Ye and Chen, Wuyang and Yang, Yang and Wang, Zhangyang},
title = {In Defense of the Triplet Loss Again: Learning Robust Person Re-Identification With Fast Approximated Triplet Loss and Label Distillation},
booktitle = {Proceedings of the IEEE/CVF Conference on Computer Vision and Pattern Recognition Workshops (CVPRW)},
month = {June},
pages = {389--402},
year = {2020}
}

@inproceedings{he2020momentum,
  title={Momentum contrast for unsupervised visual representation learning},
  author={He, Kaiming and Fan, Haoqi and Wu, Yuxin and Xie, Saining and Girshick, Ross},
  booktitle={Proceedings of the IEEE/CVF Conference on Computer Vision and Pattern Recognition (CVPR)},
  pages={9729--9738},
  year={2020}
}

@inproceedings{yao2024resad,
  title={ResAD: A Simple Framework for Class Generalizable Anomaly Detection},
  author={Yao, Xincheng and Chen, Zixin and Gao, Chao and Zhai, Guangtao and Zhang, Chongyang},
  booktitle={Proceedings of the Advances in Neural Information Processing Systems (NeurIPS)},
  volume={37},
  pages={125287--125311},
  year={2024}
}

@inproceedings{tn3k2021,
  title={Multi-task learning for thyroid nodule segmentation with thyroid region prior},
  author={Gong, Haifan and Chen, Guanqi and Wang, Ranran and Xie, Xiang and Mao, Mingzhi and Yu, Yizhou and Chen, Fei and Li, Guanbin},
  booktitle={IEEE International Symposium on Biomedical Imaging (ISBI)},
  pages={257--261},
  year={2021},
  organization={IEEE}
}

@article{clinicdb2015,
  title={WM-DOVA maps for accurate polyp highlighting in colonoscopy: Validation vs. saliency maps from physicians},
  author={Bernal, Jorge and S{\'a}nchez, F Javier and Fern{\'a}ndez-Esparrach, Gloria and Gil, Debora and Rodr{\'\i}guez, Cristina and Vilari{\~n}o, Fernando},
  journal={Computerized Medical Imaging and Graphics (CMIG)},
  pages={99--111},
  year={2015},
  publisher={Elsevier}
}

@article{colondb2015,
  title={Automated polyp detection in colonoscopy videos using shape and context information},
  author={Tajbakhsh, Nima and Gurudu, Suryakanth R and Liang, Jianming},
  journal={IEEE Transactions on Medical Imaging (TMI)},
  pages={630--644},
  year={2015},
  publisher={IEEE}
}

@inproceedings{adam,
  author       = {Diederik P. Kingma and
                  Jimmy Ba},
  editor       = {Yoshua Bengio and
                  Yann LeCun},
  title        = {Adam: {A} Method for Stochastic Optimization},
  booktitle    = {International Conference on Learning Representations (ICLR)},
  pages={321--338},
  year         = {2015}
}

@inproceedings{cosineannealinglr,
  title={SGDR: Stochastic Gradient Descent with Warm Restarts},
  author={Loshchilov, Ilya and Hutter, Frank},
  booktitle={Proceedings of the International Conference on Learning Representations (ICLR)},
  year={2017},
  pages = {812--826}
}

@inproceedings{edocc,
  author       = {Philipp Liznerski and
                  Lukas Ruff and
                  Robert A. Vandermeulen and
                  Billy Joe Franks and
                  Marius Kloft and
                  Klaus{-}Robert M{\"{u}}ller},
  title        = {Explainable Deep One-Class Classification},
  booktitle    = {International Conference on Learning Representations (ICLR)},
  publisher    = {OpenReview.net},
  pages = {712~721},
  year         = {2021}
}

@inproceedings{vinyals2016matching,
  title={Matching networks for one shot learning},
  author={Vinyals, Oriol and Blundell, Charles and Lillicrap, Timothy and Wierstra, Daan and others},
  booktitle={Proceedings of the Advances in Neural Information Processing Systems (NeurIPS)},
  volume={29},
  pages = {256~268},
  year={2016}
}

@inproceedings{snell2017prototypical,
  title={Prototypical networks for few-shot learning},
  author={Snell, Jake and Swersky, Kevin and Zemel, Richard},
  booktitle={Proceedings of the Advances in Neural Information Processing Systems (NeurIPS)},
  volume={30},
  pages = {134~147},
  year={2017}
}

@inproceedings{yeh2022decoupled,
  title={Decoupled contrastive learning},
  author={Yeh, Chun-Hsiao and Hong, Cheng-Yao and Hsu, Yen-Chi and Liu, Tyng-Luh and Chen, Yubei and LeCun, Yann},
  booktitle={European Conference on Computer Vision (ECCV)},
  pages={668--684},
  year={2022},
  organization={Springer}
}

@inproceedings{wang2023seggpt,
  title={Seggpt: Towards segmenting everything in context},
  author={Wang, Xinlong and Zhang, Xiaosong and Cao, Yue and Wang, Wen and Shen, Chunhua and Huang, Tiejun},
  booktitle={Proceedings of the IEEE/CVF International Conference on Computer Vision (ICCV)},
  pages={1130--1140},
  year={2023}
}

@inproceedings{shrivastava2016training,
  title={Training region-based object detectors with online hard example mining},
  author={Shrivastava, Abhinav and Gupta, Abhinav and Girshick, Ross},
  booktitle={Proceedings of the IEEE conference on Computer Vision and Pattern Recognition (CVPR)},
  pages={761--769},
  year={2016}
}

@inproceedings{codella2018skin,
  title={Skin lesion analysis toward melanoma detection: A challenge at the 2017 international symposium on biomedical imaging (isbi), hosted by the international skin imaging collaboration (isic)},
  author={Codella, Noel CF and Gutman, David and Celebi, M Emre and Helba, Brian and Marchetti, Michael A and Dusza, Stephen W and Kalloo, Aadi and Liopyris, Konstantinos and Mishra, Nabin and Kittler, Harald and others},
  booktitle={2018 IEEE 15th international symposium on biomedical imaging (ISBI 2018)},
  pages={168--172},
  year={2018},
  organization={IEEE}
}

@article{xing2025unsupervised,
  title={Unsupervised anomaly detection with a temporal continuation, confidence-aware VAE-GAN},
  author={Xing, Zeyu and Mehmood, Owais and Smith, William AP},
  journal={Pattern Recognition (PR)},
  volume={166},
  pages={111699},
  year={2025},
  publisher={Elsevier}
}

@article{yang2024slsg,
  title={SLSG: Industrial image anomaly detection with improved feature embeddings and one-class classification},
  author={Yang, Minghui and Liu, Jing and Yang, Zhiwei and Wu, Zhaoyang},
  journal={Pattern Recognition (PR)},
  volume={156},
  pages={110862},
  year={2024},
  publisher={Elsevier}
}

@article{zhang2025dc,
  title={DC-AD: A divide-and-conquer method for few-shot anomaly detection},
  author={Zhang, Jiajun and Yang, Zhouwang and Song, Yanzhi},
  journal={Pattern Recognition (PR)},
  volume={162},
  pages={111360},
  year={2025},
  publisher={Elsevier}
}

@article{fan2026finegrainedad,
  title={Towards fine-grained vision-language alignment for few-shot anomaly detection},
  author={Fan, Yuanting and Liu, Jun and Chen, Xiaochen and Gao, Bin-Bin and Li, Jian and Liu, Yong and Peng, Jinlong and Wang, Chengjie},
  journal={Pattern Recognition},
  volume={178},
  pages={113316},
  year={2026},
  doi={10.1016/j.patcog.2026.113316}
}

@article{shu2026adversarial,
  title={Adversarial supervised contrastive feature learning for cross-modal retrieval},
  author={Shu, Xin and Guo, Yikang and Ren, Shou Gang},
  journal={Pattern Recognition (PR)},
  volume={176},
  pages={113256},
  year={2026},
  publisher={Elsevier}
}

@article{li2026prototype,
  title={A prototype correction multi-scale feature reconstruction network for industrial anomaly detection},
  author={Li, Lanxiao and Yan, Chunjuan and Song, Da and Wang, Binghui and Wang, Chuanxu},
  journal={Pattern Recognition (PR)},
  volume={177},
  pages={113331},
  year={2026},
  publisher={Elsevier}
}

@article{chen2026mpfr,
  title={MPFR: Memory Prompt Feature Reconstruction for Continual Anomaly Detection and Segmentation},
  author={Chen, Yichi and Tao, Xian and Chen, Bin and Wang, Junjie and Zhang, Yuan and Chun, Pang-Jo and Li, Xianfeng and Zhou, Xinmiao},
  journal={Pattern Recognition (PR)},
  pages={112946},
  year={2026},
  publisher={Elsevier}
}

@article{guo2025memory,
  title={A memory and retrieval transformer-based unsupervised learning model for anomaly detection and segmentation},
  author={Guo, Jiawei and Song, Ge and Wang, Yi},
  journal={Pattern Recognition (PR)},
  pages={113004},
  year={2025},
  publisher={Elsevier}
}

@article{wang2024restoring,
  title={Restoring vision in hazy weather with hierarchical contrastive learning},
  author={Wang, Tao and Tao, Guangpin and Lu, Wanglong and Zhang, Kaihao and Luo, Wenhan and Zhang, Xiaoqin and Lu, Tong},
  journal={Pattern Recognition (PR)},
  volume={145},
  pages={109956},
  year={2024},
  publisher={Elsevier}
}

@article{zhang2025odmgis,
  title={ODMGIS: An outlier detection method based on multi-granularity information sets},
  author={Zhang, Pengfei and He, Zhaoxuan and Wang, Dexian and Jiang, Tao and Li, Baolin and Liu, Jia and Huang, Wei and Li, Tianrui},
  journal={IEEE Transactions on Fuzzy Systems},
  year={2025},
  publisher={IEEE}
}

@article{yang2026explainable,
  title={Explainable Deep Reinforcement Learning for Anomaly Detection in IoT-Enabled Metaverse Healthcare: Toward Trustworthy Cyber Threat Intelligence},
  author={Yang, Jing and Xu, Xu and Khan, Muhammad Attique and Brahim, Ghassen Ben and Baili, Jamel and Por, Lip Yee and Li, Congsheng},
  journal={Research},
  pages={1245},
  year={2026},
  publisher={AAAS}
}

@article{zhang2023multi,
  title={A multi-source information fusion model for outlier detection},
  author={Zhang, Pengfei and Li, Tianrui and Wang, Guoqiang and Wang, Dexian and Lai, Pei and Zhang, Fan},
  journal={Information Fusion},
  pages={192--208},
  year={2023},
  publisher={Elsevier}
}

@inproceedings{gu2024filo,
  title={{FiLo}: Zero-Shot Anomaly Detection by Fine-Grained Description and High-Quality Localization},
  author={Gu, Zhaopeng and Zhu, Bingke and Zhu, Guibo and Chen, Yingying and Li, Hao and Tang, Ming and Wang, Jinqiao},
  booktitle={Proceedings of the 32nd ACM International Conference on Multimedia (ACM MM)},
  pages={2041--2049},
  year={2024},
  doi={10.1145/3664647.3680685}
}
\end{document}